\documentclass[11pt,logo,onecolumn,copyright]{nvidiatechreport}
\usepackage[numbers,sort&compress]{natbib}
\usepackage{fontawesome5}
\usepackage{tikz}
\usepackage{verbatim}
\usepackage{upquote}
\usetikzlibrary{arrows.meta,calc}
\newcolumntype{Y}{>{\raggedright\arraybackslash}X}
\newcolumntype{P}[1]{>{\raggedright\arraybackslash}p{#1}}
\newcommand{\code}[1]{\texttt{#1}}

\usepackage[skins,breakable]{tcolorbox}
\usepackage{placeins}
\usepackage{pdflscape}

\definecolor{nvgreen}{HTML}{76B900}
\definecolor{linkblue}{HTML}{1A3E8C}
\definecolor{diagramgreen}{HTML}{76B900}
\definecolor{diagramborder}{HTML}{C4CCBC}
\colorlet{diagramfill}{nvgreen!8}
\definecolor{diagramtext}{HTML}{253126}
\renewcommand{\titlefont}{\color{nvgreen}\normalfont\bfseries\fontsize{18}{23}\selectfont}
\hypersetup{allcolors=linkblue}

\newtcolorbox{keypoints}{enhanced,breakable,colback=nvgreen!8,frame hidden,
  boxrule=0pt,sharp corners,borderline west={3pt}{0pt}{nvgreen},
  left=8pt,right=8pt,top=4pt,bottom=4pt,before skip=10pt,after skip=10pt}
\newtcolorbox{codebox}{enhanced,breakable,colback=black!4,frame hidden,
  boxrule=0pt,sharp corners,borderline west={3pt}{0pt}{nvgreen},
  left=8pt,right=8pt,top=3pt,bottom=3pt,fontupper=\small,
  before skip=8pt,after skip=8pt}
\tikzset{
  flow/.style={-{Stealth[length=2mm]},draw=diagramgreen,semithick},
  diagram label/.style={font=\sffamily\scriptsize,text=diagramtext,align=center},
  diagram box/.style={draw=diagramborder,fill=white,rounded corners=2pt,
    align=center,font=\sffamily\small,text=diagramtext,inner sep=5pt},
}

\newcommand{\nocatitle}{NVIDIA-Labs Open Computer Agent (NOCA)}
\newcommand{\nocaauthorsfirst}[1]{Xuelin~Li#1Abhishek~Pillai#1Samir~Kumar~Nayak#1Yuan~Chen}
\newcommand{\nocaauthorssecond}[1]{Samyak~Shrimali#1Sanjana~Somayajula#1Michael~Fu#1Kris~Murphy#1Nicola~Sessions}
\newcommand{\authorsep}{\hspace{2em}}

\title{\begin{center}
  \nocatitle\\
  Secure, Scalable Computer Use
\end{center}}
\author{%
  \begin{minipage}{\linewidth}
    \centering
    \nocaauthorsfirst{\authorsep}\par\vspace{0.25em}
    \nocaauthorssecond{\hspace{1.35em}}\par\vspace{1.4em}
    \href{https://github.com/NVIDIA/NOCA}{%
      {\normalsize\textcolor{black}{\faGithub}\hspace{0.35em}%
      \textcolor{diagramgreen}{\texttt{NVIDIA/NOCA}}}%
    }
  \end{minipage}%
}
\hypersetup{
  pdftitle={\nocatitle},
  pdfauthor={\nocaauthorsfirst{, }, \nocaauthorssecond{, }},
  pdfsubject={Technical white paper, working draft}
}

\begin{document}

\begin{abstract}
Computer-use agents act on a machine through its graphical interface, browser, and shell, which lets them complete workflows that no application API exposes.
Such an agent acts with a user's authority while it reads content that anyone may have written.
The central security question is whether it can complete an authorized task while controls outside the model keep its effects within the task's scope.
Much of the research on these agents concerns how models perceive interfaces and choose actions, usually in benchmark environments that are reset after each episode.
On a persistent machine, further problems arise at the boundary between the model and its environment.
An agent that reads untrusted content while holding credentials puts their full authority at risk, an action can take effect before its outcome is observed, the interface can change between the observation a model reasons about and the action it issues, and a model's claim that a task is complete is not evidence that it is.
We present NVIDIA-Labs Open Computer Agent (NOCA), an open-source research framework for studying secure computer use.
NOCA separates proposal from authority: models propose plans, actions, and completion assessments, while NOCA's task runtime, outside the model, decides which proposals take effect, maintains the task state, and determines when the task is complete.

(1)~\textbf{Separation of authority across agent, host, and target}.
The agent runs in a sandbox created by OpenShell, an open-source secure runtime that isolates agents under filesystem, network, and process policies; NOCA's host services keep model-provider and host-managed tool credentials outside the sandbox, and the target is reachable only through authenticated controllers.
A threat model states what a misled or compromised agent can still reach, and an analysis of the target session identifies the paths to effects that these controls leave to the target account.
Because each agent is paired with its own target, independent tasks can run in parallel on virtual and physical machines.
(2)~\textbf{Evidence-grounded completion}.
Tasks are decomposed into typed plans with explicit requirements, and a task completes only when each satisfied requirement cites an eligible observation recorded during execution and no action has an unresolved outcome.
(3)~\textbf{Effect-aware execution and recovery}.
Each graphical action is bound to the observation it was chosen from and is refused if that observation has become stale, which closes the gap between observing the interface and acting on it.
The runtime records in-flight actions before dispatch, binds each human approval to the exact action it authorizes, and, after an interruption, reconciles actions with uncertain effects instead of replaying them.
We also describe how secure computer use can be measured, with controls and evaluation outside the authority of the agent under test.
(4)~We report \textbf{state-of-the-art results on OSWorld} and evaluate NOCA on three further benchmarks.
NOCA scores 90.8\% on the updated 360-task OSWorld 1.0 suite.
In our OSWorld 2.1 leaderboard comparison, NOCA ranked first by mean partial score (83.0\%) and achieved 44.4\% full success on 108 tasks.
On MyPCBench and WeaveBench, NOCA scored higher than each leaderboard entry that uses the same model with a different harness, and it passed 76.4\% of the WebArena-Verified tasks it ran.
\end{abstract}

\maketitle

\section{Introduction}

A computer-use agent operates a machine through the same desktop, browser, and terminal that a person uses. This lets it complete workflows that no application API exposes, such as reading values from a web page, entering them in a desktop spreadsheet, and checking the saved file. Research on these agents has advanced quickly on the model side: grounding instructions in screenshots, learning action policies from demonstrations, and measuring task success in realistic desktop environments~\citep{cua-seeclick,cua-omniparser,cua-uitars,cua-opencua,osworld,bench-osworld2}. The runtime that connects a model to a machine has received less attention, although it determines what an action means once the environment is persistent, shared, and only partially observable. It also determines what the agent is allowed to do. An agent that operates a user's computer acts with that user's authority, while it reads content that anyone may have written. The central security question for computer use is therefore whether an agent can complete an authorized task while controls outside the model keep its effects within the task's scope.

Benchmark environments are typically reset after each episode, and their evaluators inspect the final state directly. A persistent machine offers neither of these conveniences, and four problems follow. The first concerns authority, and the other three concern the integrity of the task record.
\begin{keypoints}
\begin{itemize}[leftmargin=1.2em]
  \item \textbf{Unscoped authority.} The agent reads untrusted content, such as web pages and documents, while it holds access to a machine, models, and external tools. If the agent also holds the credentials behind those services, a misled or faulty agent inherits all of their authority. Even without those credentials, the agent acts through a user session on the target, where its reach is set by the account rather than by the task.
  \item \textbf{Side effects without reliable acknowledgment.} A click or command can change the machine before its result reaches the agent. If the connection fails mid-action, the agent's record cannot show whether the change took place. Repeating the action may apply it twice, and skipping it may lose it. Distributed systems face the same ambiguity when a request's reply is lost.
  \item \textbf{Stale observations.} A window can move, a dialog can open, or a person can use the desktop between the observation a model reasons about and the action it issues. The resulting time-of-check-to-time-of-use gap lets a correct decision land on the wrong control.
  \item \textbf{Unverified completion.} A model that reports a file as saved has not shown that the file exists or holds the right values. Each interface offers different evidence of progress: a screenshot shows the dialog on screen, a browser response shows the selected page and its elements, and a terminal response shows a command's output and exit status. Without a common record of that evidence, success reduces to the model's self-report.
\end{itemize}
\end{keypoints}

\begin{figure}[htbp]
  \centering
  \begin{tikzpicture}[
  boundary/.style={draw=diagramborder,fill=diagramfill,rounded corners=3pt},
  boundary title/.style={font=\sffamily\small\bfseries,text=diagramtext},
  component/.style={diagram box,text width=3.3cm,minimum height=0.94cm},
  path label/.style={diagram label,fill=white,inner sep=2pt},
  credentials/.style={diagram label,text width=3.6cm},
]
  \draw[boundary] (-2.04,-2.55) rectangle (2.04,2.31);
  \draw[boundary] (3.65,-2.55) rectangle (7.73,2.31);
  \draw[boundary] (9.34,-2.55) rectangle (13.42,2.31);

  \node[boundary title] at (0,2.00) {Host};
  \node[boundary title] at (5.69,2.00) {OpenShell sandbox};
  \node[boundary title] at (11.38,2.00) {Target};

  \node[component] (cli) at (0,1.19) {CLI and\\OpenShell gateway};
  \node[component] (router) at (0,0.03) {Model router\\{\scriptsize To model providers}};
  \node[component] (relay) at (0,-1.13) {Host relay\\{\scriptsize MCP and file transfer}};

  \node[component,minimum height=3.27cm] (agent) at (5.69,0.03)
    {\textbf{Agent loop}\\[2pt]{\scriptsize Native, Codex, or Lite}\\[10pt]
     \textbf{Task record}\\[2pt]{\scriptsize Plans, observations,\\and artifacts}};

  \node[component] (computer) at (11.38,1.19) {Computer controller\\{\scriptsize Desktop}};
  \node[component] (browser) at (11.38,0.03) {Browser controller\\{\scriptsize Chromium}};
  \node[component] (terminal) at (11.38,-1.13) {Terminal controller\\{\scriptsize Shell}};

  \draw[diagramborder] (-1.85,-1.85) -- (1.85,-1.85);
  \draw[diagramborder] (3.84,-1.85) -- (7.54,-1.85);
  \draw[diagramborder] (9.53,-1.85) -- (13.23,-1.85);
  \node[credentials] at (0,-2.20) {\textbf{Credentials:} provider keys, tool credentials, SSH logins};
  \node[credentials] at (5.69,-2.20) {\textbf{Credentials:} target CA certificate and bearer token};
  \node[credentials] at (11.38,-2.20) {\textbf{Credentials:} TLS keys and token verifiers};

  \draw[flow] (cli.east) -- node[path label,above] {Task control} (agent.west |- cli.east);
  \draw[flow] (agent.west |- router.east) -- node[path label,above] {Inference} (router.east);
  \draw[flow] (agent.west |- relay.east) -- node[path label,above] {Relay calls} (relay.east);
  \draw[flow] (agent.east |- computer.west) -- node[path label,above] {HTTPS} (computer.west);
  \draw[flow] (agent.east |- browser.west) -- (browser.west);
  \draw[flow] (agent.east |- terminal.west) -- (terminal.west);
\end{tikzpicture}
  \caption{The three domains of a deployment and the channels between them. Each domain holds only the credentials listed at its base. The sandbox reaches models and host-managed tools through host services, and it reaches the target only through the controllers.}
  \label{fig:architecture}
\end{figure}
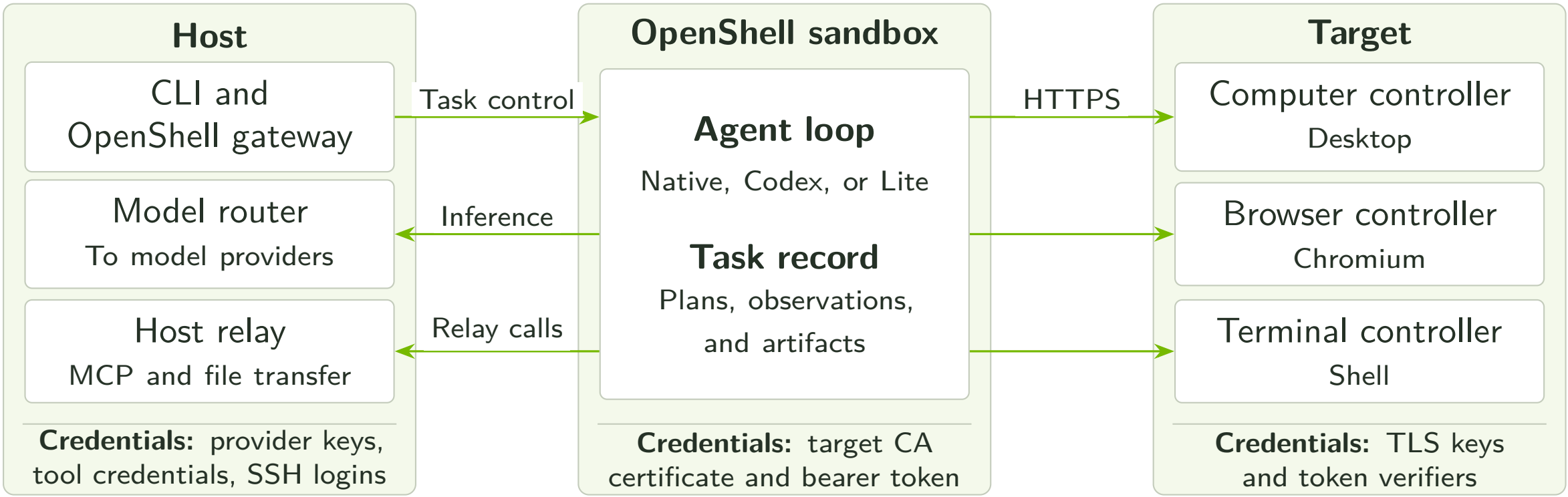

NOCA addresses these problems by separating proposal from authority. Models propose plans, actions, and completion assessments. A task runtime outside the model validates each proposal, maintains the task state, records the evidence each step collects, and decides when the task is complete. Several of its mechanisms borrow from transaction processing: actions are checked against versioned interface state before they execute, in-flight work is recorded before dispatch, and actions with uncertain outcomes are reconciled against the machine rather than replayed. Authority is divided among three domains (Figure~\ref{fig:architecture}): a host, an agent sandbox, and the target machine.

NOCA builds on OpenShell~\citep{openshell} and divides the work as follows.
\begin{keypoints}
\begin{itemize}[leftmargin=1.2em,itemsep=2pt]
  \item \textbf{OpenShell provides isolation.} OpenShell is an open-source secure runtime for autonomous agents. Its gateway creates sandboxes and enforces filesystem, network, and process policies on the code that runs inside them. It determines where the agent's code runs and what that code can reach.
  \item \textbf{NOCA's task runtime decides what takes effect.} It runs in the sandbox, validates the models' proposals, keeps the task record, and decides when a task is complete.
  \item \textbf{NOCA's host services hold the credentials.} A model router, a tool relay, and a file-transfer broker on the host check each request from the sandbox and add the credentials it needs, so the agent never receives them.
  \item \textbf{NOCA's controllers act on the target.} Services on the target machine execute desktop, browser, and terminal actions and check each one against the target's current state.
\end{itemize}
\end{keypoints}
OpenShell describes itself as a runtime, but in this paper \emph{runtime} refers only to NOCA's task runtime. We refer to OpenShell by its parts: the gateway, the sandbox, and its policy.

This paper makes the following contributions.
\begin{keypoints}
\begin{itemize}[leftmargin=1.2em]
  \item \textbf{Separation of authority across agent, host, and target} (Sections~\ref{sec:architecture}, \ref{sec:host-services}, and~\ref{sec:security}). The agent runs in an OpenShell sandbox under filesystem and network policies. It reaches models and host-managed tools through host services that keep their credentials outside the sandbox, and it reaches the target only through authenticated controllers. A threat model states which resources a misled or compromised agent can still reach, and an analysis of the target session identifies the paths to effects that these controls do not bound (Section~\ref{sec:target-authority}). We also show which properties hold when the controllers are driven by the native runtime, another agent, or a direct caller (Section~\ref{sec:entry-points}). Because each agent is paired with its own target, independent tasks can run in parallel on virtual and physical machines without sharing task state.
  \item \textbf{Evidence-grounded completion} (Section~\ref{sec:runtime}). A planner decomposes a request into a typed plan of explicit requirements and dependent steps, which the runtime validates and schedules across desktop, browser, and terminal executors. An assessor model judges each requirement, and the runtime accepts success only when every satisfied requirement cites an eligible observation, one recorded during execution by a completed step whose effects have settled, and no action has an unresolved outcome (Section~\ref{sec:assessment}).
  \item \textbf{Effect-aware execution and recovery} (Sections~\ref{sec:runtime-recovery} and~\ref{sec:controllers}). Each graphical action carries the identity and version of the observation it was chosen from, and the target controller refuses the action if it detects that the observed interface has changed. The runtime records in-flight steps before dispatch, binds each human approval to the exact action and arguments it authorizes, and fixes the task's configuration for its lifetime. After an interruption, it identifies actions with uncertain effects and resolves them by inspecting the machine or asking a person.
  \item \textbf{A method for measuring secure computer use} (Section~\ref{sec:secure-measurement}). We describe an experimental arrangement in which the controls and the evaluator lie outside the authority of the agent under test, together with measures that report task completion and unauthorized effects jointly and keep a model's refusal distinct from a control's block.
  \item \textbf{An open implementation and evaluation} (Sections~\ref{sec:evaluation} and~\ref{sec:related-research}). We release the task runtime, host services, target controllers, and deployment tooling, report OSWorld, WebArena-Verified, MyPCBench, and WeaveBench results with the configuration of each run, and compare NOCA's design with existing computer-use systems.
\end{itemize}
\end{keypoints}

NOCA does not train models. Each runtime role can use any model the host can route to, so the runtime can be studied independently of a particular model. The evidence requirement constrains what a success claim must cite, not what the cited observations mean. Whether an observation establishes a requirement remains the assessor model's judgment.

\Needspace{5\baselineskip}
Section~\ref{sec:architecture} presents the system architecture, Section~\ref{sec:runtime} the task runtime, and Section~\ref{sec:controllers} the target controllers. Section~\ref{sec:host-services} describes the host services through which the sandbox reaches models, external tools, and the target's files. Section~\ref{sec:security} defines the threat model, shows how each security property is enforced, and analyzes the authority the agent holds on the target, and Section~\ref{sec:secure-measurement} describes how secure computer use can be measured. Section~\ref{sec:operations} describes how people intervene in and inspect running tasks. Section~\ref{sec:evaluation} reports the evaluation, Section~\ref{sec:related-research} reviews related work and compares NOCA with existing systems, Section~\ref{sec:limitations} discusses limitations, and Section~\ref{sec:conclusion} concludes.

\section{System Architecture}
\label{sec:architecture}

NOCA divides a deployment into three domains, each with its own state, credentials, and failure behavior (Figure~\ref{fig:architecture}). The \emph{host} manages the deployment and holds the model-provider keys, tool credentials, and SSH logins for targets. The \emph{agent sandbox} runs the agent loop and keeps the task record.\footnote{This paper uses \emph{agent sandbox} and \emph{OpenShell sandbox} interchangeably.} The \emph{target} is the machine the agent operates. Controllers on the target execute actions and own the execution state that those actions depend on. Credentials stay with the domain that uses them. The sandbox holds only the credential for its own target, and host services check each request before adding the credentials it needs.

\subsection{Domains and their authority}

\paragraph{Host.}
The host runs four components: a command-line interface (CLI) that provisions and links the other domains, the OpenShell gateway, which creates sandboxes and enforces their policies~\citep{openshell}, a model router, and a relay. Sandboxes address models by alias. The router maps each alias to a configured upstream model, adds the provider credential, and forwards the request (Section~\ref{sec:inference}). The relay carries signed requests for host-managed Model Context Protocol (MCP) tools and for file transfers to the target. It records an approval for each call on the host and attaches credentials that the sandbox never receives (Section~\ref{sec:extensions}). The host also records which sandbox is linked to which target.

\paragraph{Agent sandbox.}
Each agent runs in an OpenShell sandbox, a Linux container where the agent runs as a non-root user under filesystem and network policies that the gateway enforces. A sandbox is created only from an agent image whose signature and digest have been verified (Section~\ref{sec:release-integrity}). It holds the agent loop, the task record and its artifacts, and the credential for its linked target. Its network policy allows connections only to the host router, the controller ports of the linked target, and a short list of other endpoints.

\paragraph{Target.}
The target is a virtual machine (VM), a physical machine, or the host itself. Three controllers run on it as HTTPS services, one each for the desktop, a Chromium browser, and a shell (Section~\ref{sec:controllers}). Each controller verifies the sandbox's bearer token and runs operations with the permissions of the target account. Controllers own their execution state, including observation identities, browser sessions, and asynchronous operations, and they check each action against that state before running it.

\Needspace{12\baselineskip}
Table~\ref{tab:ownership} summarizes what each domain stores, which credentials it holds, and what survives a restart. This division determines how the system fails. Because the sandbox commits the task record, the record survives a restart of the agent process. Restarting a controller invalidates its in-memory identifiers, but application state and files on the target persist. Intent thus persists in the sandbox and effects persist on the target, but the identifiers that connect the two do not. Recovery after an interruption must therefore reconcile the task record against the target instead of replaying actions (Section~\ref{sec:runtime-recovery}).

\noindent
\begin{minipage}{\linewidth}
  \centering
  \captionsetup{hypcap=false}
  \captionof{table}{State, credentials, and lifetimes in each domain.}
  \label{tab:ownership}
  \small
  \begin{tabularx}{\linewidth}{@{}P{2.1cm}YYY@{}}
    \toprule
    Domain & State & Credentials held & Lifetime \\
    \midrule
    Host & Deployment records, sandbox--target links, router routes, approvals for relayed calls & Model-provider keys, host-managed tool credentials, SSH logins for targets, gateway identity & Host operations reconcile owned resources and update local registries. \\
    \addlinespace[3pt]
    Agent sandbox & Plans, checkpoints, observations, approvals and responses, session databases, uploaded inputs & Controller CA certificate and bearer token for the linked target & The task record survives an agent restart and is removed when the sandbox is destroyed. \\
    \addlinespace[3pt]
    Target & Observation identities, browser sessions, shell and asynchronous operation records & Controller TLS keys and token verifiers & In-memory identifiers are lost when a controller restarts. Application state and files persist. \\
    \bottomrule
  \end{tabularx}
\end{minipage}

\subsection{The sandbox--target pair}

A sandbox linked to one target is NOCA's unit of both isolation and parallelism. Linking writes the controller address, CA certificate, and client token into the sandbox and adds the target's controller ports to the sandbox's network policy. Unlinking removes both. The host enforces two invariants: a target is linked to at most one sandbox, and a sandbox runs at most one active task. A task that is paused, interrupted, or waiting keeps its reservation, so it resumes on the same target.

\begin{figure}[htbp]
  \centering
  \begin{tikzpicture}[
  pair/.style={diagram box,fill=diagramfill,text width=3.9cm,minimum height=0.92cm},
  path label/.style={diagram label,fill=white,inner sep=1pt},
]
  \node[diagram box,fill=diagramfill,text width=14.65cm,minimum height=0.90cm]
    (host) at (5.4,2.80) {\textbf{Host}\\{\scriptsize CLI, OpenShell gateway, and shared model router}};

  \node[pair] (agent-a) at (0,1.42)
    {\textbf{OpenShell sandbox A}\\{\scriptsize Task record and evidence}};
  \node[pair] (agent-b) at (5.4,1.42)
    {\textbf{OpenShell sandbox B}\\{\scriptsize Task record and evidence}};
  \node[pair] (agent-c) at (10.8,1.42)
    {\textbf{OpenShell sandbox C}\\{\scriptsize Task record and evidence}};

  \node[pair] (target-a) at (0,0)
    {\textbf{Target A}\\{\scriptsize Provisioned VM}};
  \node[pair] (target-b) at (5.4,0)
    {\textbf{Target B}\\{\scriptsize Registered workstation}};
  \node[pair] (target-c) at (10.8,0)
    {\textbf{Target C}\\{\scriptsize Registered VM}};

  \draw[flow] (agent-a.north |- host.south) -- (agent-a.north);
  \draw[flow] (agent-b.north |- host.south) -- (agent-b.north);
  \draw[flow] (agent-c.north |- host.south) -- (agent-c.north);
  \draw[flow] (agent-a.south) -- (target-a.north);
  \draw[flow] (agent-b.south) -- (target-b.north);
  \draw[flow] (agent-c.south) -- (target-c.north);
\end{tikzpicture}
  \caption{Independent sandbox--target pairs on one host. Pairs share no task state or credentials, so tasks run in parallel by adding pairs, but they share the host's container engine and model router.}
  \label{fig:topology}
\end{figure}
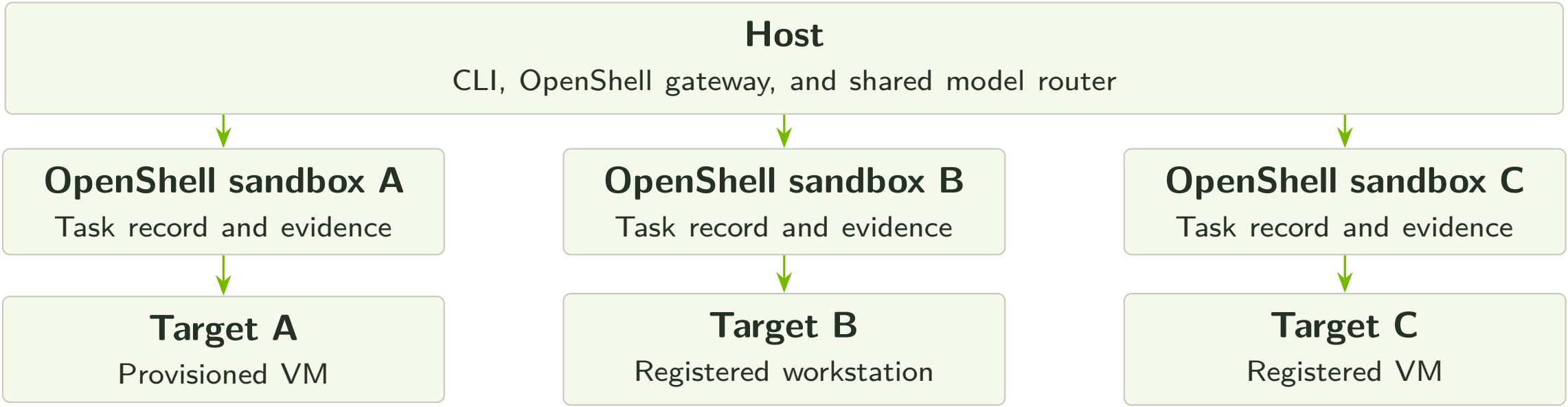

Because pairs share neither task state nor credentials, running more tasks in parallel only requires adding pairs (Figure~\ref{fig:topology}). Pairs do share capacity, however: the container engine, the model router, and upstream model endpoints limit how many tasks can progress at once.

These invariants cover the agents that NOCA manages, not every actor that can reach a target. A person at the desktop, another program, or a client outside the host's registry can change the target during a task. NOCA therefore does not assume exclusive control of a target. Controllers check each action against the target's current state (Section~\ref{sec:controllers}), and the runtime judges what its actions achieved from fresh observations, not from its own record of what it did (Section~\ref{sec:runtime}).

\subsection{Agent loops on a common substrate}
\label{sec:runtime-configuration}

The sandbox--target pair does not dictate which agent loop runs in it. NOCA supports three loops on the same substrate, and the loop is chosen when the sandbox is created.

\begin{keypoints}
\begin{itemize}[leftmargin=1.2em,itemsep=0.3\baselineskip]
  \item \textbf{Native.} NOCA's own runtime, built on Pydantic AI~\citep{pydantic-ai}, plans the task, schedules steps across desktop, browser, and terminal executors, and gates completion on recorded evidence (Section~\ref{sec:runtime}).
  \item \textbf{Codex.} OpenAI Codex, a third-party coding agent, runs in a dedicated sandbox image and calls the same controllers. It sends model requests through the host router using the Responses API (Section~\ref{sec:inference}). The packaged configuration turns off Codex's own approval prompts and sandbox (\code{approval\_policy=never}, \code{sandbox\_mode=danger-full-access}), so isolation comes from OpenShell instead. The host reads Codex's results and events and can pause or stop it with the same task commands it uses for the native runtime.
  \item \textbf{Lite.} No model runs in the sandbox. An external caller, such as a script, a person, or an agent running its own loop elsewhere, sends one controller request at a time. Lite checks each request against the route catalog of the deployed controllers, records it before sending it, and returns the controller's response status and body. The caller keeps its own context and chooses each action.
\end{itemize}
\end{keypoints}

The guarantees that a loop receives depend on where they are enforced. Controllers authenticate every request and bind each desktop action to an observation. OpenShell enforces isolation, and the host router keeps provider credentials out of the sandbox. Because these mechanisms sit below the agent loop, their guarantees hold for every loop. In contrast, evidence-gated completion, approvals, checkpoints, and reconciliation (Section~\ref{sec:runtime}) belong to the native runtime and apply only to it, as does access to the host relay (Section~\ref{sec:extensions}). This layering lets NOCA host agent loops that it did not write without weakening the guarantees beneath them. It also allows different loops to be compared with the same targets, controllers, and isolation.

\subsection{Targets}

A target can be a VM provisioned by NOCA, an existing VM or physical machine registered over SSH, or the host itself. Controller packages are built for Linux, macOS, and Windows, so the same agent loops can run on all three operating systems. Desktop control requires a graphical session that the computer controller can access. When NOCA creates a VM by cloning a prepared base image, it rotates the clone's SSH, desktop, and controller credentials before registering the clone, so clones of the same base do not share credentials. Appendix~\ref{app:deployment} describes how the host manages the gateway, sandboxes, and targets, and lists the supported platforms.

\section{Native Task Runtime}
\label{sec:runtime}

The native runtime applies the separation of proposal from authority to a single task. Three model roles make proposals. The \emph{planner} turns a request into requirements and a plan of dependent steps, each \emph{executor} chooses the tool calls that carry out one step, and the \emph{assessor} judges whether each requirement has been met. The \emph{orchestrator} is deterministic code that holds authority over the task. It validates each plan, schedules ready steps, admits or holds tool calls, records observations, and decides when the task is complete. No model output changes the task record until the orchestrator has checked it.

\begin{figure}[!htbp]
  \centering
  \begin{tikzpicture}[
  stage/.style={diagram box,text width=6.6cm,minimum height=1.0cm},
  model/.style={stage},
  authority/.style={stage,draw=diagramgreen,line width=0.9pt},
  record/.style={stage,fill=diagramfill},
  side/.style={diagram box,text width=4.2cm,minimum height=1.0cm},
  side record/.style={side,fill=diagramfill},
  path note/.style={diagram label,inner sep=1pt},
  exchange/.style={flow,{Stealth[length=2mm]}-{Stealth[length=2mm]}},
  swatch/.style={draw=diagramborder,fill=white,rounded corners=1pt,minimum width=0.5cm,minimum height=0.3cm,inner sep=0pt},
]
  \node[diagram label,font=\sffamily\small] (request) at (6.0,0) {\textbf{Task request}};
  \node[model] (planner) at (6.0,-1.15)
    {\textbf{Planner}\\Proposes requirements and a step graph};
  \node[authority] (dispatch) at (6.0,-2.65)
    {\textbf{Orchestrator: validate and dispatch}\\Checks the plan, checkpoints a ready batch};
  \node[model] (execute) at (6.0,-4.15)
    {\textbf{Executors}\\Propose tool calls and return step results};
  \node[authority] (commit) at (6.0,-5.65)
    {\textbf{Orchestrator: commit results}\\Records observations and outcomes};
  \node[model] (assess) at (6.0,-7.15)
    {\textbf{Assessor}\\Judges requirements and cites evidence};
  \node[authority] (check) at (6.0,-8.65)
    {\textbf{Orchestrator: check assessment}\\Coverage and evidence eligibility};
  \node[record] (finish) at (6.0,-10.15)
    {\textbf{Success recorded}\\Conclusion, statuses, and citations};

  \node[side] (operator) at (13.8,-2.65)
    {\textbf{Operator}\\Approval or clarification};
  \node[side] (target) at (13.8,-4.15)
    {\textbf{Target controllers}\\Desktop, browser, terminal};
  \node[side record] (store) at (13.8,-5.65)
    {\textbf{Task record}\\Checkpoints and evidence};
  \node[side] (halt) at (13.8,-10.15)
    {\textbf{Pause or fail}\\Attended or unattended run};

  \draw[flow] (request) -- (planner);
  \draw[flow] (planner) -- (dispatch);
  \draw[flow] (dispatch) -- (execute);
  \draw[flow] (execute) -- (commit);
  \draw[flow] (commit) -- node[path note,right=3pt] {Required steps complete} (assess);
  \draw[flow] (assess) -- (check);
  \draw[flow] (check) -- node[path note,right=3pt] {Checks pass} (finish);

  \draw[exchange,densely dashed] (dispatch.east) -- (operator.west);
  \draw[flow] ($(execute.east)+(0,0.15)$) -- node[path note,above=2pt] {Admitted calls} ($(target.west)+(0,0.15)$);
  \draw[flow] ($(target.west)+(0,-0.15)$) -- node[path note,below=2pt] {Observations} ($(execute.east)+(0,-0.15)$);
  \draw[flow] (commit.east) -- node[path note,above=2pt] {Commit} (store.west);

  \coordinate (inner rail) at (1.95,0);
  \coordinate (outer rail) at (0.55,0);
  \draw[flow] ($(commit.west)+(0,0.2)$) -- (inner rail |- {$(commit.west)+(0,0.2)$})
    -- node[path note,sloped,above=2pt] {More ready steps} (inner rail |- dispatch.west)
    -- (dispatch.west);
  \draw[flow,-] ($(commit.west)+(0,-0.2)$)
    -- node[path note,below=2pt,pos=0.55] {Step failed} (outer rail |- {$(commit.west)+(0,-0.2)$});
  \draw[flow] (check.west)
    -- node[path note,below=2pt,pos=0.55] {Work remains} (outer rail |- check.west)
    -- node[path note,sloped,above=2pt,pos=0.62] {Replan within budget} (outer rail |- planner.west)
    -- (planner.west);
  \fill[diagramgreen] (outer rail |- {$(commit.west)+(0,-0.2)$}) circle[radius=1.2pt];

  \coordinate (correction rail) at (9.85,0);
  \draw[flow] ($(check.east)+(0,0.18)$) -- (correction rail |- {$(check.east)+(0,0.18)$})
    -- node[path note,right=3pt] {Correct citations} (correction rail |- assess.east)
    -- (assess.east);
  \draw[flow] ($(check.east)+(0,-0.18)$) -| node[path note,above=2pt,pos=0.3] {Evidence gaps persist} (halt.north);

  \node[swatch] (lm) at (2.6,-11.35) {};
  \node[diagram label,anchor=west] at ($(lm.east)+(0.1,0)$) {Model role (proposes)};
  \node[swatch,draw=diagramgreen,line width=0.9pt] (lo) at (6.3,-11.35) {};
  \node[diagram label,anchor=west] at ($(lo.east)+(0.1,0)$) {Orchestrator (decides)};
  \node[swatch,fill=diagramfill] (lr) at (10.05,-11.35) {};
  \node[diagram label,anchor=west] at ($(lr.east)+(0.1,0)$) {Recorded state};
\end{tikzpicture}
  \caption{Native task execution. Model roles propose plans, tool calls, and assessments, and the orchestrator validates each proposal before it changes the task record. Loops return to the scheduler for more ready steps, to the planner when work remains, and to the assessor when citations need correction.}
  \label{fig:native-execution}
\end{figure}
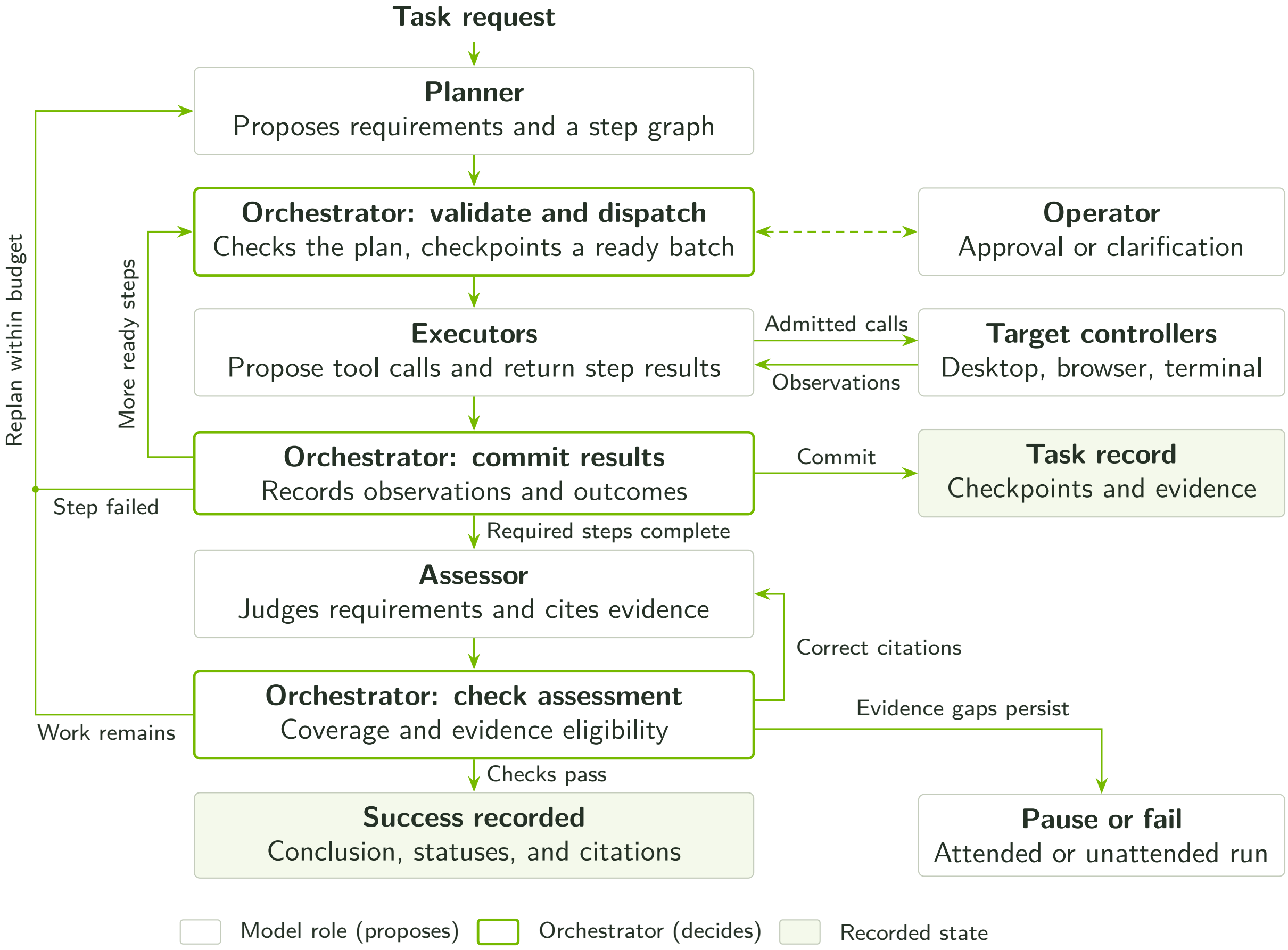

Figure~\ref{fig:native-execution} shows the resulting control flow. Once the planner's plan passes validation, the orchestrator saves a checkpoint and dispatches each batch of ready steps. Each executor works on the linked target through desktop, browser, or terminal tools and returns a result with its observations. A failed step that blocks progress returns the task to the planner. When the required steps finish, the assessor judges the requirements against the recorded evidence, and the orchestrator records success, asks for a corrected assessment, or replans. A request for approval or clarification pauses the task, and after an interruption the runtime reconciles uncertain effects before it continues. The rest of this section describes these mechanisms, and Appendix~\ref{app:runtime-defaults} lists their default limits.

\subsection{Plan validation and scheduling}

A plan is a typed proposal, not a script. Given the task, the current requirements, and descriptions of the relevant tools and skills, the planner returns a plan or asks for clarification. The plan lists the requirements and one or more steps, each with a unique ID, a description, a tool profile, dependency IDs, and optional skills. The orchestrator rejects a plan that contains fields outside the schema, duplicate steps or dependencies, unknown or self-referential dependencies, or a cycle~\citep{noca-repo}. Only a plan that passes these checks becomes active, and from then on only the orchestrator changes the task state.

Each tool profile gives a step a tool catalog and instructions, and it reserves the target resources that the step may use (Table~\ref{tab:profiles}). The scheduler uses these reservations to decide which ready steps can run together. A batch admits a step only if its resources are disjoint from those of the steps already selected. Under the current profiles, a browser step and a terminal step can run together, while a desktop step reserves the desktop, terminal, and workspace and runs alone. The native runner supports this parallel scheduling, but managed deployments run steps sequentially in plan order. In either mode, independent tasks run concurrently on separate sandbox--target pairs (Section~\ref{sec:architecture}).

\begin{table}[htbp]
  \centering
  \caption{Native executor profiles. Each step receives the tool catalog and instructions for its profile.}
  \label{tab:profiles}
  \small
  \begin{tabularx}{\linewidth}{@{}P{3cm}P{3.2cm}Y@{}}
    \toprule
    Profile & Reserved resources & Profile-specific operations \\
    \midrule
    \code{computer\_use} & Desktop, terminal, workspace & Screenshot and accessibility observations, pointer and keyboard input, supported file transfer \\
    \code{browser\_use} & Desktop & Chromium navigation, tabs, page state, indexed elements, clipboard and downloads \\
    \code{terminal\_use} & Terminal, workspace & Target shell and file operations, supported file transfer, local task commands and files \\
    \bottomrule
  \end{tabularx}
\end{table}

Replanning preserves verified work. When a requirement changes, a step fails, or an assessment finds unfinished work, the planner can propose a replacement plan. The current plan stays active until the replacement passes validation. The new plan can carry a completed step forward by its ID with \code{reuse=true}. The orchestrator then restores the recorded step definition instead of the planner's restatement of it. It accepts the reuse only if the step completed with cited evidence, left no unresolved calls, operations, or human requests, and its artifacts still exist. Any new attempt needs a fresh ID, so a step that has already run is never re-run under its old identity.

\subsection{Tool admission and observations}

The orchestrator admits each tool call that an executor's model proposes. It validates the call's arguments and applies the native approval policy. By default, read-only desktop and terminal calls proceed automatically, such as taking a screenshot, capturing an accessibility snapshot, or running a recognized read-only command. Approval is required for desktop actions that can change state, commands outside the recognized read-only set, unknown tools, and every browser call, because any browser call can open a browser session. Operators can pre-approve ordinary native tools when they create a task. File-transfer overwrites and relayed MCP calls follow separate rules (Section~\ref{sec:extensions}).

Each approval is bound to one action. When a call needs approval or a step needs clarification, the runtime saves the request, links it to the plan that produced it, and pauses at a safe point. A response is accepted only if it matches the open request, and the scheduler resumes the executor with the approved call and its exact arguments. An approval granted against an earlier state of the target is invalidated if the target has since changed, and an interrupted action that may have changed the target must be approved again (Section~\ref{sec:runtime-recovery}). Approvals let a person oversee a runtime that is working correctly. They are not a boundary against a compromised sandbox, which holds the controller credential (Section~\ref{sec:threat-model}).

Observations are the unit of evidence. Each observation records its own ID, the tool and call IDs, the result, and references to any artifacts. Large binary payloads such as screenshots are stored as separate files. An executor's structured step result states whether the step completed, cites the observations that support it, describes the state it left on the target, and passes facts to later steps. A controller response confirms only what its service can establish. For example, the terminal controller returns an operation ID for a queued command, which the caller polls for completion. The desktop controller reports that an input was dispatched separately from the screenshot it captures afterward.

\subsection{Context across steps}

\begin{figure}[htbp]
  \centering
  \begin{tikzpicture}[
  role/.style={diagram box,text width=4.2cm,minimum height=1.42cm},
]
  \node[diagram box,fill=diagramfill,text width=14.55cm] (record) at (5.2,2)
    {\textbf{Persisted task record}\\Task, plan, step results, observation references, operator input};

  \node[role] (planner) at (0,0)
    {\textbf{Planner}\\Step outcomes, state, facts,\\and brief evidence excerpts};
  \node[role] (executor) at (5.2,0)
    {\textbf{Executor}\\Dependency evidence and\\recent tool exchanges};
  \node[role] (assessor) at (10.4,0)
    {\textbf{Assessor}\\Requirements and evidence\\from the active plan};

  \node[diagram box,fill=diagramfill,text width=8.5cm] (files) at (5.2,-2.65)
    {\textbf{Task artifact files}\\Original context archives and screenshot evidence};

  \draw[flow] (planner.north |- record.south) -- (planner.north);
  \draw[flow] (executor.north |- record.south) -- (executor.north);
  \draw[flow] (assessor.north |- record.south) -- (assessor.north);
  \draw[flow] ($(executor.south)+(-1,0)$)
    -- node[diagram label,left] {Archive older exchanges\\during compaction}
    ($(files.north)+(-1,0)$);
  \draw[flow] ($(files.north)+(1,0)$)
    -- node[diagram label,right] {Retrieve archived\\detail when needed}
    ($(executor.south)+(1,0)$);
\end{tikzpicture}
  \caption{Task context and retained history. Each role receives a view built from the task record. An executor's compacted history is archived as files that it can retrieve on demand.}
  \label{fig:task-context}
\end{figure}
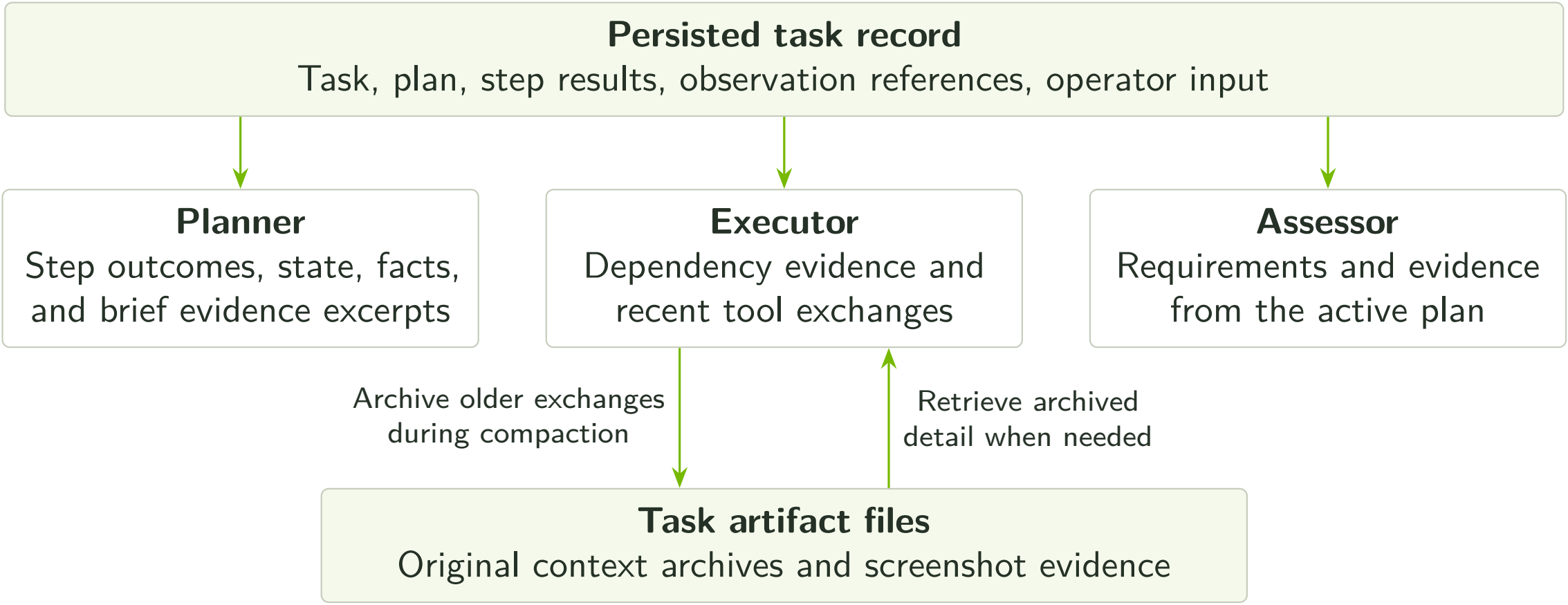

Steps share information through the task record, not through a shared conversation. From the saved state, the orchestrator builds each role's view of the task, which we call the task whiteboard (Figure~\ref{fig:task-context}). For example, a desktop step that exports a report records the file's path, and a later terminal step that depends on it receives that path in its view.

Each role receives the context it needs for its proposal. The planner receives step outcomes, the state each step left on the target, recorded facts, and short excerpts of evidence. The assessor receives the full observations of steps in the active plan. An executor receives bounded excerpts of the evidence cited by the steps it depends on, along with brief excerpts of their most recent observations. When an excerpt is not enough, the executor can page through an earlier step's observations with \code{step\_details} or reopen a screenshot by its observation ID with \code{inspect\_image}. Bounded views keep the prompt small, and on-demand retrieval keeps all recorded evidence available to the executor.

During a long step, tool exchanges accumulate in the executor's input. The runtime can compact this history when the estimated input exceeds a configured threshold or when the attached screenshots grow too large. Compaction is off by default. It cuts the history only between complete tool exchanges, so each call stays with its result. The older exchanges are archived and replaced in the prompt by a single handoff. The handoff records the objective, constraints, verified progress, working state, unresolved details, and remaining work, and the prompt keeps the original task and the recent exchanges. When an exact detail matters, the executor can read archived messages with \code{recall\_context}. The runtime keeps a compacted history only if it is valid and smaller than the original.

\subsection{Completion assessment}
\label{sec:assessment}

A completion claim must cite evidence. The assessor returns a typed assessment with a conclusion and one outcome per requirement. Each outcome gives the requirement ID, a reason, a status (\code{satisfied}, \code{unmet}, or \code{unknown}), and citations, each of which pairs a \code{step\_id} with an \code{observation\_id}. For example, to show that a report was saved, the assessor can cite a terminal observation that shows the file's path and contents.

The assessor and the orchestrator divide the judgment. The assessor decides what the observations establish. The orchestrator checks only structure and eligibility. Each requirement must appear exactly once, and each satisfied requirement must cite at least one eligible observation. An observation is eligible if it comes from a completed step in the active plan whose external effects have settled, that left no unresolved call, operation, or human request, and whose artifacts are available. Calls that look up skills or tools, or that reread earlier observations, do not count as new evidence.

This division has a limit. The orchestrator verifies that each citation points to real, settled evidence, but not that the evidence supports the claim. An assessor could cite an eligible observation that is irrelevant to the requirement, and the check would still pass. The evidence gate therefore does not prove that a success claim is correct. It makes every claim traceable to recorded observations that a person or a second assessor can audit.

If an assessment's coverage or citations are invalid, the orchestrator asks the assessor to correct it, up to twice per plan. If a cited observation belongs to a completed step that was dropped during replanning, the orchestrator can restore that step for reuse once per task and request a new assessment. If the evidence is still invalid, the outcome depends on whether a person is available. An \emph{attended} run, in which a person can answer the runtime's requests, pauses for inspection. An \emph{unattended} run, in which no one can, fails. Unmet requirements lead to replanning within the task's budget. A task succeeds only when the required steps have finished, every requirement is satisfied with eligible evidence, and no effect or request remains unresolved.

\subsection{Persistence and crash recovery}
\label{sec:runtime-recovery}

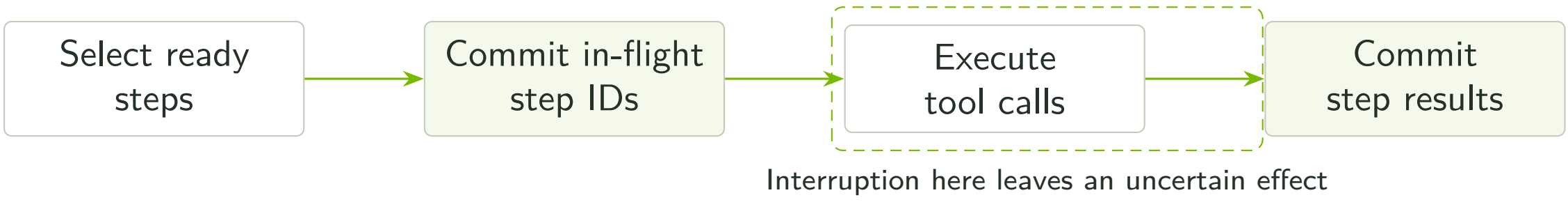
\begin{figure}[htbp]
  \centering
  \begin{tikzpicture}[
  stage/.style={diagram box,text width=2.5cm,minimum height=0.95cm},
  commit/.style={stage,fill=diagramfill},
]
  \draw[diagramgreen,densely dashed,rounded corners=3pt] (6.45,-0.68) rectangle (10.55,0.68);
  \node[diagram label,anchor=north] at (8.5,-0.72)
    {Interruption here leaves an uncertain effect};

  \node[stage] (ready) at (0,0) {Select ready\\steps};
  \node[commit] (checkpoint) at (4,0) {Commit in-flight\\step IDs};
  \node[stage] (dispatch) at (8,0) {Execute\\tool calls};
  \node[commit] (commit) at (12,0) {Commit\\step results};

  \draw[flow] (ready) -- (checkpoint);
  \draw[flow] (checkpoint) -- (dispatch);
  \draw[flow] (dispatch) -- (commit);
\end{tikzpicture}
  \caption{Native batch checkpoints. Shaded boxes are database commits. An interruption inside the dashed region can leave an effect on the target that the task record does not show, and the in-flight step IDs identify where to reconcile.}
  \label{fig:lifecycle}
\end{figure}

The runtime records intent before it acts. Before dispatching a batch, the orchestrator commits a checkpoint that lists the in-flight step IDs (Figure~\ref{fig:lifecycle}). Model and controller calls then run outside any database transaction, and their results are committed afterward. Suppose an application finishes writing a file just before the runner is interrupted. The effect has happened, but its result was never committed, and the checkpoint identifies the step whose effect is uncertain. The task record is a SQLite database with write-ahead logging. Each progress write checks that the caller still owns the task and that the record is at the expected revision, so a stale runner cannot overwrite newer state. Related updates, such as the state change, step results, input requests, and events, are committed together.

An unfinished task is in one of six states: \code{planning}, \code{running}, \code{pausing}, \code{paused}, \code{awaiting\_input}, or \code{interrupted}. A finished task ends as \code{succeeded}, \code{failed}, or \code{stopped}. A pause request stops scheduling and lets active work settle, and a stop ends the task cooperatively. Either request is recorded before the runner reaches the requested state. After a crash, the last recorded state can remain visible until a later operation detects that the runner has abandoned its ownership.

A resumed task keeps its task ID and restores its saved plan, evidence, input state, and resource counts. The task's configuration is fixed for its lifetime, so a resume is refused if the configuration has changed. Limits are the exception and are handled as described in Section~\ref{sec:runtime-budgets}. The runtime then compares target fingerprints for the active tool profiles. The desktop fingerprint records the controller's service instance, the root and resource identities with their generation and epoch (counters that the controller advances when a window is replaced or may have changed; Section~\ref{sec:controllers}), the screen geometry, and the focused window. The browser fingerprint records the session, the current page with its URL and title, and the page's interactive elements. The terminal fingerprint records the working directory. Because a fingerprint covers only selected fields, a match does not show that nothing changed inside an application, and further observations may be needed.

Recovery resolves uncertain effects instead of replaying them. The runtime polls or settles outstanding terminal operations and marks the affected steps as interrupted. A call rejected before dispatch can be corrected, and a lost read can be repeated, because neither changed the target. When a call may have changed the target and its outcome is unknown, the runtime records its ID as an \code{uncertain\_call\_id}. In an attended run, the operator is asked what happened on the target, and per-action approval is restored even if ordinary tools were pre-approved. An unattended run replans and inspects the target, up to a fixed number of recoveries per task.

\subsection{Execution budgets and retries}
\label{sec:runtime-budgets}

Budgets bound how much work a task can do, regardless of what the models propose. A task has a limit on the number of steps it attempts across all of its plans, and each step has a limit on the number of model predictions it makes. A single prediction can request several tools. An optional request budget counts every model request, including requests for planning, execution, vision, assessment, and compaction, as well as provider retries. The scheduler reserves capacity so that an assessment can still run when the budget is nearly spent. When a task resumes, its prior usage carries forward and the stricter of the saved and current limits applies.

The runtime retries transient model failures with exponential backoff and jitter within a fixed time window. It honors a numeric \code{Retry-After} header if the delay fits within that window. Retries in the provider SDK are disabled, so every attempt appears in the audit log and counts against the request budget. Invalid tool calls have a separate correction limit. A call that may have changed the target is never retried when its outcome is uncertain. The runtime enters recovery instead.

\subsection{Worked example: exporting a report}
\label{sec:report-export}

Consider the following request, submitted to a native sandbox linked to an Ubuntu target.

\begin{quote}
Export the April 2026 sales report from the desktop app to \nolinkurl{/home/analyst/reports/sales-april.pdf}. Check that the month and total in the PDF match the April entry on the sales dashboard.
\end{quote}

The request has two acceptance conditions. The PDF must exist at the requested path, and its month and total must match the dashboard. The runtime keeps the original request as a requirement and adds the distinct requirements returned by the planner, so the assessor judges both the request as a whole and each condition. The planner proposes four steps.

\begin{keypoints}
\begin{enumerate}[leftmargin=1.4em,itemsep=0.25\baselineskip]
  \item \textbf{Read the dashboard.} A browser step records the April 2026 entry and its sales total of \$184,320.
  \item \textbf{Check the destination.} A terminal step checks that the folder exists and that the output path is unused.
  \item \textbf{Export the report.} After the first two steps finish, a desktop step opens the April report and saves it as a PDF through the export dialog.
  \item \textbf{Check the PDF.} Using the dashboard and export results, a terminal step checks that the file is readable and compares its month and total with the dashboard values.
\end{enumerate}
\end{keypoints}

\begin{figure}[!htbp]
  \centering
  \begin{tikzpicture}[
  plan step/.style={diagram box,text width=3.85cm,minimum height=1.40cm},
]
  \node[plan step] (dashboard) at (0,0.94)
    {\textbf{1. Read the dashboard}\\Browser\\April 2026, \$184,320};
  \node[plan step] (destination) at (0,-0.94)
    {\textbf{2. Check destination}\\Terminal\\Confirm path is unused};
  \node[plan step] (export) at (5.35,0)
    {\textbf{3. Export the report}\\Desktop\\Save \texttt{sales-april.pdf}};
  \node[plan step] (verify) at (10.70,0)
    {\textbf{4. Check the PDF}\\Terminal\\Verify file and values};

  \coordinate (export entry) at (2.675,0);
  \draw[draw=diagramgreen,semithick,rounded corners=3pt] (dashboard.east) -- (export entry |- dashboard.east)
    -- (export entry);
  \draw[draw=diagramgreen,semithick,rounded corners=3pt] (destination.east) -- (export entry |- destination.east)
    -- (export entry);
  \draw[flow] (export entry) -- (export.west);
  \draw[flow] (export.east) -- (verify.west);

  \coordinate (reference route) at ($(dashboard.north)+(0,0.48)$);
  \draw[flow] (dashboard.north) -- (reference route)
    -- node[diagram label,above=2pt] {Reference month and total}
    (verify.north |- reference route) -- (verify.north);
\end{tikzpicture}
  \caption{Report export task graph. Arrows point from a step to the steps that wait for it. The PDF check depends on both the export and the dashboard values.}
  \label{fig:report-export-plan}
\end{figure}
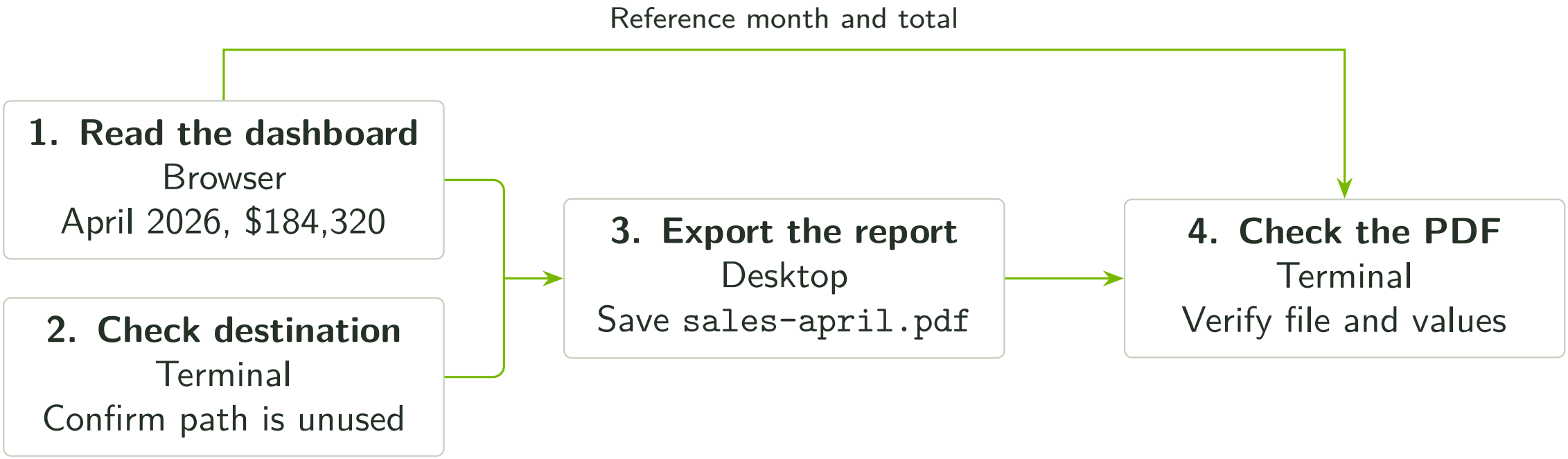

In Figure~\ref{fig:report-export-plan}, each arrow points from a step to a step that waits for it. The dashboard result goes directly to the PDF check, which also waits for the export.

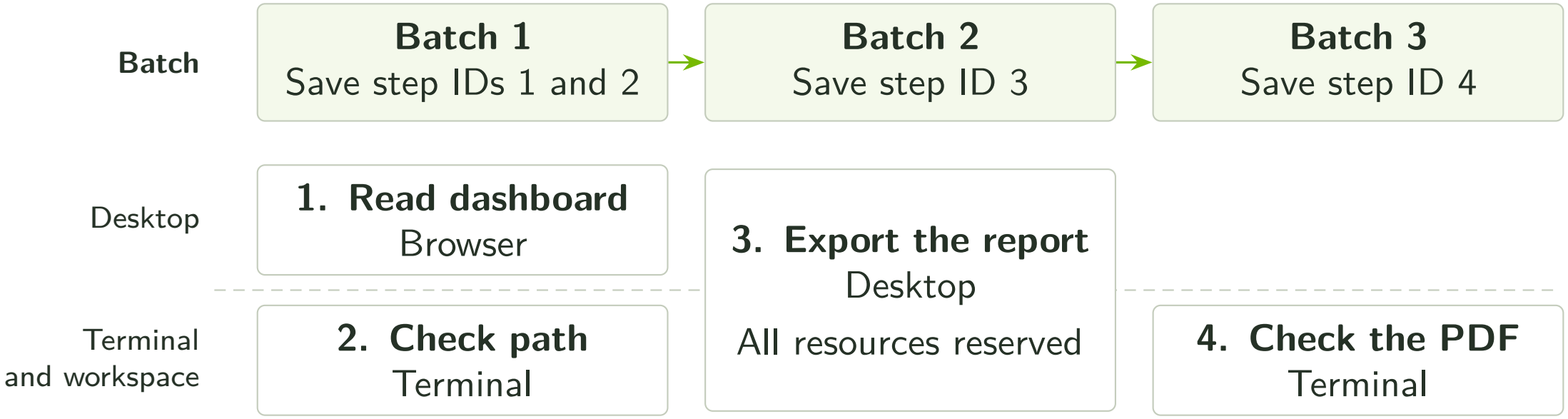
\begin{figure}[!htbp]
  \centering
  \begin{tikzpicture}[
  checkpoint/.style={diagram box,text width=3.45cm,minimum height=1.04cm,fill=diagramfill},
  reservation/.style={diagram box,text width=3.45cm,minimum height=0.94cm},
  resource/.style={diagram label,anchor=east,align=right},
]
  \draw[diagramborder,densely dashed] (0.2,-0.65) -- (12.65,-0.65);
  \node[resource] at (0.2,1.46) {\textbf{Batch}};
  \node[resource] at (0.2,0) {Desktop};
  \node[resource] at (0.2,-1.3) {Terminal\\and workspace};

  \node[checkpoint] (first) at (2.50,1.46)
    {\textbf{Batch 1}\\Save step IDs 1 and 2};
  \node[checkpoint] (second) at (6.65,1.46)
    {\textbf{Batch 2}\\Save step ID 3};
  \node[checkpoint] (third) at (10.80,1.46)
    {\textbf{Batch 3}\\Save step ID 4};

  \node[reservation] at (2.50,0) {\textbf{1. Read dashboard}\\Browser};
  \node[reservation] at (2.50,-1.3) {\textbf{2. Check path}\\Terminal};
  \node[reservation,minimum height=2.24cm] at (6.65,-0.65)
    {\textbf{3. Export the report}\\Desktop\\[3pt]All resources reserved};
  \node[reservation] at (10.80,-1.3) {\textbf{4. Check the PDF}\\Terminal};

  \draw[flow] (first.east) -- (second.west);
  \draw[flow] (second.east) -- (third.west);
\end{tikzpicture}
  \caption{Parallel batches and resource reservations for the report export. Steps 1 and 2 reserve disjoint resources and share a batch. The export reserves all resources and runs alone. Each batch's step IDs are committed before dispatch.}
  \label{fig:report-export-batches}
\end{figure}

Under parallel scheduling, the dashboard and destination checks can run in the same batch, because the browser step reserves only the desktop and the terminal step reserves only the terminal and workspace (Figure~\ref{fig:report-export-batches}). The export reserves all three resources and runs alone in the next batch, and the PDF check follows. The in-flight step IDs of each batch are committed before the batch starts. A managed deployment runs the same four steps one at a time in plan order.

\Needspace{5\baselineskip}
Under the default policy, the operator approves the browser calls, each action that changes the desktop, and the command that extracts text from the PDF. Each pending call is saved with its exact arguments, so the executor continues from the approved call when the task resumes.

When the final terminal step runs, its view of the task whiteboard already contains the export path and the expected values. The file check and the extracted text are recorded as new observations. The assessor cites the file check for the first condition, and both the dashboard observation and the PDF text for the second. The orchestrator verifies that each citation names an eligible observation from the active plan and records success.

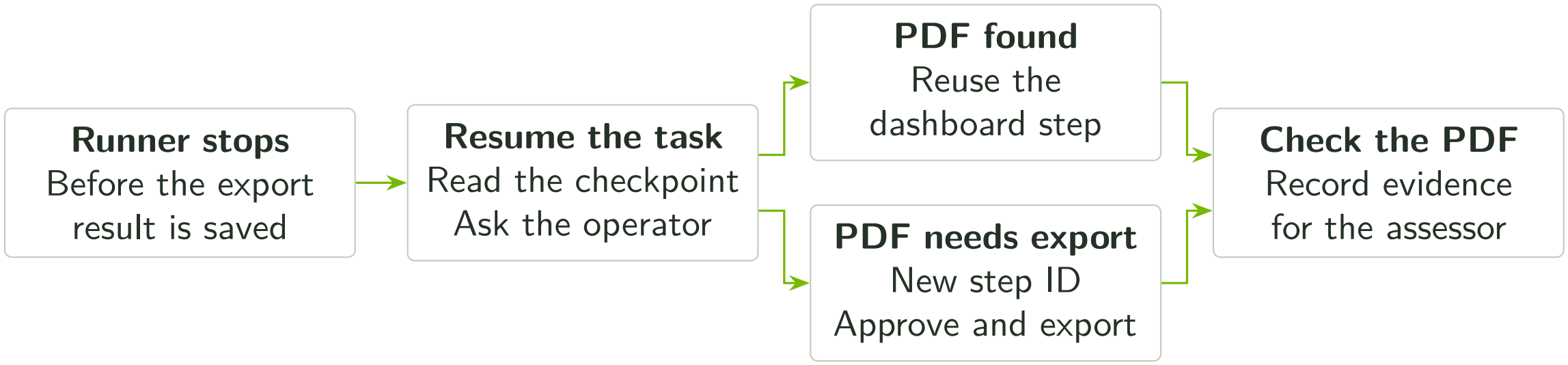
\begin{figure}[!htbp]
  \centering
  \begin{tikzpicture}[
  stage/.style={diagram box,text width=3.04cm,minimum height=1.35cm},
]
  \node[stage] (interrupted) at (0,0)
    {\textbf{Runner stops}\\Before the export\\result is saved};
  \node[stage] (review) at (3.90,0)
    {\textbf{Resume the task}\\Read the checkpoint\\Ask the operator};
  \node[stage] (present) at (7.80,0.97)
    {\textbf{PDF found}\\Reuse the\\dashboard step};
  \node[stage] (repeat) at (7.80,-0.97)
    {\textbf{PDF needs export}\\New step ID\\Approve and export};
  \node[stage] (verify) at (11.70,0)
    {\textbf{Check the PDF}\\Record evidence\\for the assessor};

  \draw[flow] (interrupted.east) -- (review.west);
  \coordinate (branch route) at (5.85,0);
  \coordinate (review upper) at ($(review.east)+(0,0.27)$);
  \coordinate (review lower) at ($(review.east)+(0,-0.27)$);
  \draw[flow] (review upper) -- (branch route |- review upper) |- (present.west);
  \draw[flow] (review lower) -- (branch route |- review lower) |- (repeat.west);
  \coordinate (check route) at (9.75,0);
  \draw[flow] (present.east) -- (check route |- present.east)
    |- ($(verify.west)+(0,0.27)$);
  \draw[flow] (repeat.east) -- (check route |- repeat.east)
    |- ($(verify.west)+(0,-0.27)$);
\end{tikzpicture}
  \caption{Recovery after an interrupted report export. The runtime does not replay the export. It establishes what happened on the target, and both outcomes end with a fresh PDF check.}
  \label{fig:report-export-recovery}
\end{figure}

Now suppose that the application saves the PDF just before the runner stops, so the export result is never committed. On resume, the checkpoint shows that the export step was in flight, so its effect is uncertain. In an attended run, the runtime asks the operator what happened on the target. If the PDF exists, the planner can carry the completed dashboard step forward with \code{reuse=true} and add a new terminal step that checks the file. If the file is missing or incomplete, the planner adds a new export step with a fresh ID, and that step needs approval again. Both paths end with a PDF check that gives the assessor fresh evidence (Figure~\ref{fig:report-export-recovery}).

\section{Target Controllers}
\label{sec:controllers}

A model chooses an action from an observation, but by the time the action reaches the target, the interface may have changed. NOCA places the check at the point of execution. The controller that executes an action also owns the state the action was chosen from, and it refuses the action if that state is no longer current. The approach resembles optimistic concurrency control in databases, where a write carries the version it was computed from and is rejected if the stored version has moved on. Here the versioned objects are windows, accessibility trees, and their positions on screen.

Each target runs three HTTPS controllers: a computer controller for the desktop, a browser controller for Chromium, and a terminal controller for a shell. They differ in how much of their state they can version, and therefore in how strongly they can bind an action to an observation (Table~\ref{tab:controllers}). The computer controller versions every desktop root it exposes, using a generation that changes when a window or other root is replaced and an epoch that advances when it may have changed (Section~\ref{sec:computer-controller}), and it binds each action to an observation. The browser controller tracks sessions and tabs but not versions of the page. The terminal controller tracks a persistent shell and its asynchronous operations. In all three, the client verifies the server certificate and supplies a bearer token. Computer tokens can restrict operations and bind a principal to discovered resources, while browser and terminal tokens grant service-wide access. Session, command, and observation identifiers are local to their service process, so a controller restart invalidates them~\citep{noca-repo}.

\begin{table}[htbp]
  \centering
  \caption{How each controller binds a request to its state, what staleness it detects, and what evidence it returns. The ports are the managed defaults.}
  \label{tab:controllers}
  \small
  \begin{tabularx}{\linewidth}{@{}P{2.2cm}YYY@{}}
    \toprule
    Controller & Request binding & Staleness check & Evidence returned \\
    \midrule
    Computer (8000) & A retained \code{state\_id} and a visual or semantic target & Generations and epochs at admission and lease; live preflight before dispatch & Per-action outcome, dispatch and cleanup facts, and a successor observation when available \\
    \addlinespace[3pt]
    Browser (8001) & \code{session\_id}, selected tab, and an element index for indexed actions & An index that cannot be resolved is rejected; the page itself is not versioned & Route-specific \code{result}, a screenshot for state requests, and download status where applicable \\
    \addlinespace[3pt]
    Terminal (8002) & Command or file parameters, and an \code{operation\_id} for asynchronous work & None; each command runs against the shell's current state & \code{success}, \code{return\_code}, output, error, working directory, or a pollable operation record \\
    \bottomrule
  \end{tabularx}
\end{table}

\subsection{Computer controller}
\label{sec:computer-controller}

\paragraph{Versioned desktop state.}
When the computer controller discovers a desktop, display, process, or window root, it issues an ID bound to the authenticated principal and the service instance. Internally, it tracks each root by a resource key, its native identity, and its generation. A generation identifies one lifetime of a root or worker, and a resource epoch counts the possible mutations that the controller knows about. If an application replaces a window with a new one of the same title, bindings from the old generation become invalid. An observation records the generations and epochs it was taken under, and its \code{state\_id} names that version of the desktop.

\paragraph{Visual observations.}
A screenshot of the selected root is taken under a read lease, and the geometry, focus, media metadata, and resource epoch are recorded with the image. The controller returns the image inline or provides an artifact ID for authenticated retrieval. Scaling, root bounds, and display placement can affect where a point in the capture falls on the desktop, so the action contract specifies both \code{capture\_px} and \code{desktop\_px}. Model-size metadata describes the coordinate transform, and the returned image bytes are preserved. To find a control, the agent can inspect a crop and then map the chosen point back to the original retained observation before clicking.

\paragraph{Semantic observations.}
Platform accessibility objects are owned by a supervised subprocess. It normalizes a bounded set of nodes from the native provider and records their supported actions, bounds, and relationships. A retained snapshot carries native references that can ground actions, while an exported snapshot is for inspection only. Search, expansion, and inspection use the stored tree, and results are paged with cursors bound to the principal, state, and query or reference. To collect more descendants, the client takes another snapshot. If the worker restarts, its earlier native references are invalidated, although some stored data can still be read for inspection.

\begin{figure}[htbp]
  \centering
  \begin{tikzpicture}[
  stage/.style={diagram box,text width=2.45cm,minimum height=1.5cm},
  check/.style={stage,draw=diagramgreen,line width=0.9pt},
  path note/.style={diagram label,inner sep=1pt},
]
  \node[stage] (observe) at (0,0)
    {\textbf{Observe}\\{\scriptsize Capture a root and issue a \code{state\_id}}};
  \node[check] (admit) at (3.3,0)
    {\textbf{Admit}\\{\scriptsize Scope, ownership, generations, grounding}};
  \node[check] (lease) at (6.6,0)
    {\textbf{Lease}\\{\scriptsize Recheck epochs after the wait}};
  \node[check] (preflight) at (9.9,0)
    {\textbf{Preflight}\\{\scriptsize Live focus, geometry, and occlusion}};
  \node[stage] (dispatch) at (13.2,0)
    {\textbf{Dispatch}\\{\scriptsize Record the outcome and advance epochs}};

  \draw[flow] (observe) -- (admit);
  \draw[flow] (admit) -- (lease);
  \draw[flow] (lease) -- (preflight);
  \draw[flow] (preflight) -- (dispatch);

  \coordinate (top rail) at (0,1.2);
  \draw[flow] (dispatch.north) -- (dispatch.north |- top rail)
    -- node[path note,above=2pt] {Successor observation with a new \code{state\_id}}
    (observe.north |- top rail) -- (observe.north);

  \coordinate (bottom rail) at (0,-1.2);
  \draw[flow,densely dashed] (preflight.south) -- (preflight.south |- bottom rail)
    -- node[path note,below=2pt] {Refused when the observation is stale or out of scope; the client observes again}
    (observe.south |- bottom rail) -- (observe.south);
  \draw[densely dashed,draw=diagramgreen,semithick] (admit.south) -- (admit.south |- bottom rail);
  \draw[densely dashed,draw=diagramgreen,semithick] (lease.south) -- (lease.south |- bottom rail);
  \fill[diagramgreen] (admit.south |- bottom rail) circle[radius=1.2pt];
  \fill[diagramgreen] (lease.south |- bottom rail) circle[radius=1.2pt];
\end{tikzpicture}
  \caption{A computer-controller transaction. Outlined stages are checks that can refuse the action. A refused action has no effect, and the client observes again. A dispatched batch returns a successor observation that grounds the next action.}
  \label{fig:computer-transaction}
\end{figure}
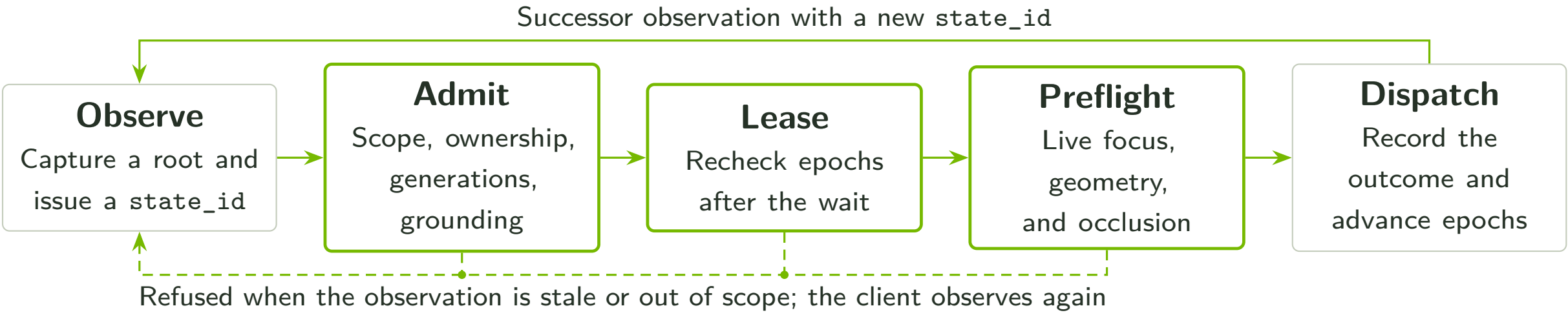

\paragraph{Three checks before execution.}
A caller sends 1--20 ordered actions through \code{POST /actions}, all tied to one base \code{state\_id}. The pointer, keyboard, and accessibility convenience routes are translated into the same contract. Three checks then run, each closing a different window (Figure~\ref{fig:computer-transaction}). At \emph{admission}, the reconciler checks the caller's scope, ownership of the observation, root and worker generations, the requested capability, and how each target is grounded in the observation. It also builds the batch's resource claims and checks the balance of any keys or mouse buttons that the batch holds down. At \emph{lease grant}, after the request has waited for a combined read and write lease, the controller checks the expected epochs again, which catches mutations made by other requests while this one waited. At \emph{live preflight}, immediately before native execution, it checks focus, geometry, and occlusion, which catches changes made outside the controller, for example by a person or another program using the desktop. A semantic operation is dispatched through its native capability using the retained reference.

\paragraph{Partial failure and retries.}
An admitted batch runs under the original transaction deadline. Dispatch and cleanup are recorded for each action, and a possible mutation advances the affected epochs. Execution stops at the first failed or uncertain action, and effects of earlier actions in the batch can persist. While the lease is still held, the controller can capture one successor observation in the same execution lane. If that capture fails, the operation record is still available, and the client can take a new observation. To deduplicate retries, a client can attach a JSON \code{idempotency\_key}, which is bound to the principal, route, and canonical request body. A retry that matches the binding joins the running request or retrieves its saved response, and reusing a key with a different binding returns a conflict.

\paragraph{What the checks do not cover.}
Epochs and leases track only the activity that the controller process knows about, and live preflight checks focus, geometry, and occlusion rather than application content. A change inside an application that leaves these properties unchanged can therefore pass the checks. Idempotency records are kept in memory, so they expire and are lost when the service restarts. When a result is uncertain after that point, the client must inspect the target before it sends another action that can change it, which is the reconciliation that the native runtime performs (Section~\ref{sec:runtime-recovery}).

\paragraph{Example.}
To export the report, the executor captures the window, finds the export control, and sends the action with the observation's \code{state\_id}. If the window moves before the click, preflight detects the geometry change and refuses the action, and the executor captures the window again and locates the control in the new image. Once the action is dispatched, the successor image shows whether the export dialog opened and what the application needs next. If the response is lost, inspecting the dialog or the output path during recovery establishes whether another export is needed.

\subsection{Browser controller}

The browser's state is the page, which changes through scripts, network responses, and navigation that the controller does not mediate. The browser controller therefore binds actions more weakly than the computer controller. It translates HTTPS calls into browser-use events and Chrome DevTools Protocol (CDP) operations. A session record is created first, and the connection to the browser opens when an operation needs it. The session identifies its selected tab by CDP target ID, and the current-state route returns structured page context and a screenshot when available. An indexed action refers to an element from the page state that the caller last read. The controller rejects an index that it cannot resolve, but it does not check that the page is unchanged since that read. After a page change, the client must read fresh state before it uses an element index again.

Most foreground calls are serialized under a session lock. On Linux, shared-CDP mode attaches to an externally managed Chromium process, with a process-wide lock for browser recovery and a separate lock for tab selection and focus. Each session tracks its selected tab, while the browser profile and other tabs can be shared. If the selected tab disappears or Chromium is recovered, the session can select a new target. During cleanup, the controller can close the tracked tab and leave the shared Chromium process and profile in place.

Navigation, indexed actions, and downloads each have their own completion signals. When a click is expected to start a download, the controller can assign a download ID and keep tracking the file after the click returns. If the response times out, it can look for changes in the download directory. Tracking draws on browser watchdog events, downloaded-path listings, and controller operation records. Because other writers to a shared directory can affect this detection, the caller checks the recorded path and file before citing a download as evidence. If a response is lost after a page change, the page or download state must be read again.

\subsection{Terminal controller}

The terminal's state is the shell itself. A command that changes the working directory or a shell variable affects the next call, so the controller keeps one persistent shell: Bash on Linux and macOS, or PowerShell on Windows, with command execution protected by a lock. To find the end of a command's output and collect its exit status, the service appends a unique completion marker to the command stream. In Bash, the marker also reports the working directory. A reader thread drains combined standard output and error into a queue for that shell instance, and a replacement shell gets a new queue.

An asynchronous command returns an operation ID in its first response. The operation can be marked as running while it waits for the shared shell, and its execution timer starts when the command is submitted to the shell. The caller polls the operation and checks the nested result. Two cases leave a command's effects uncertain. The controller can record an operation as cancelled while native execution continues, and a shell replaced after a timeout can leave detached child processes running. In both cases, files that were already written persist. The runtime therefore retains operation IDs and checks effects on the target when it reconciles interrupted work.

Direct text file operations resolve relative paths from the tracked working directory. They run with the target account's permissions, outside the command lock and independently of shell commands. On a write, the controller encodes the content before opening the destination and then replaces its contents directly. A successful HTTP response can carry a command or file failure, so the client checks the service's result fields. Appendix~\ref{app:controller-platforms} describes the native interfaces each controller uses on Linux, macOS, and Windows, and how controller health is checked.

\section{Host-Mediated Services}
\label{sec:host-services}

The sandbox reaches models, external tools, and the target's file system only through services on the host. All three services follow the same pattern. The sandbox sends a request that names what it wants, and the host checks the request against a policy, adds the credential the request needs, and forwards it. The credential never enters the sandbox, which is property P1 of the threat model (Section~\ref{sec:threat-model}). The services differ in what the host checks and in how it handles a request whose outcome is uncertain (Table~\ref{tab:host-services}).

\begin{table}[htbp]
  \centering
  \caption{The three host-mediated services. Each one keeps its credential on the host and checks a request before it adds that credential.}
  \label{tab:host-services}
  \small
  \begin{tabularx}{\linewidth}{@{}P{2.3cm}YYYY@{}}
    \toprule
    Service & Sandbox supplies & Host checks & Host adds & Uncertain outcome \\
    \midrule
    Model router & A model alias and an allowed request path & The route bound to the alias; the method and path are restricted by OpenShell policy & Provider credential and upstream model ID & Retried by the runtime within its budget (Section~\ref{sec:runtime-budgets}) \\
    \addlinespace[3pt]
    Tool relay & A signed call to a registered tool, with exact arguments & Signature, nonce, peer process, authorization scope, and a host approval bound to the call & Upstream OAuth or authorization headers & Recorded as unknown and not retried \\
    \addlinespace[3pt]
    Transfer broker & A transfer request with source and destination paths & Paths, manifests, size limits, and approval for overwrites & SSH login for the target, used over the SSH File Transfer Protocol (SFTP) & Reported with its phase for the operator to compare with the destination \\
    \bottomrule
  \end{tabularx}
\end{table}

\subsection{Model routing}
\label{sec:inference}

Model requests go from the sandbox to the host router at \nolinkurl{http://host.openshell.internal:8090/v1}. The generated OpenShell policy specifies which executables can reach this endpoint and which HTTP method and path pairs they can use. The router takes the model alias from the \code{X-Model-Id} header, or from the request's \code{model} field if the header is absent. A route binds that alias to a provider, an upstream model ID, a handler capability, and a timeout. Before forwarding, the router replaces the alias with the upstream model ID and retrieves the provider credential on the host. The route timeout applies to the forwarded request, while task budgets and controller deadlines are enforced separately. Table~\ref{tab:inference} shows how each request path is handled.

\begin{table}[htbp]
  \centering
  \caption{Router request handling by path.}
  \label{tab:inference}
  \small
  \begin{tabularx}{\linewidth}{@{}P{3.9cm}YY@{}}
    \toprule
    Request path & Typical caller & Upstream behavior \\
    \midrule
    \code{/v1/chat/completions} & Native planning, general, and role-specific models & Forward OpenAI-format requests or translate Anthropic Messages and streamed events. \\
    \code{/v1/responses} & Codex, or native with Responses selected & Forward to an upstream that implements Responses. \\
    \code{/v1/completions} & Optional native or Lite screen parser, or a compatible completion client & Dispatch by route capability. The parser handler posts the image to a configured endpoint. \\
    \code{/v1/embeddings} & Compatible API client & Forward using a compatible route and provider. \\
    \bottomrule
  \end{tabularx}
\end{table}

Because roles address models by alias, the model behind each role can change without changing the sandbox. In the packaged native runtime, planning and assessment calls use the planning alias, while executor and vision roles fall back to the general alias, and operators can choose a model for each role. In the packaged Codex setup, requests that use the general alias go through the Responses API, so an alias shared by native and Codex must have an upstream that accepts both request formats. Support for tool calls, structured output, and image input depends on the selected model and endpoint. The router supports NVIDIA, NVIDIA Cloud Functions (NVCF), OpenAI, Anthropic, and compatible local endpoints. After a route is updated, sandboxes that share the router use the new route for later requests. If a credential reload fails, the previous working snapshot can stay active while the health view reports the problem.

\subsection{Screen parsing}

With optional screen parsing enabled, native and Lite screenshot observations include element labels and bounding boxes. In the report export, the agent can use a box labeled Save to locate the control it needs to click. The packaged integration uses OmniParser~\citep{cua-omniparser}. A request to the parser alias carries an \code{image} field on \code{/v1/completions}, and the router posts that field to the configured parser URL, which runs as an independent service with its own request timeout. If native parsing fails, the executor keeps the screenshot, records the parser error, and reports a read failure. A native accessibility action does not depend on the parser, because it uses a reference from the retained semantic observation (Section~\ref{sec:controllers}).

\subsection{Input checks}

The router can check user input with NVIDIA NeMo Guardrails~\citep{nemo-guardrails}, which runs as a separate service on the host. With input checking enabled, the router sends the user text, including any supplied user history, together with the safety model and policy IDs, to NeMo Guardrails before forwarding a Chat Completions or Responses request. NeMo Guardrails calls its safety model with its own credentials, and the task-model key stays with the router. The router forwards a request when the check passes with the text intact. A request with no user content, such as a continuation that carries only tool results, proceeds directly. A policy block returns HTTP~403. If the check is unavailable, fails, or modifies the text, the router returns HTTP~503, so eligible requests fail closed if the service stops while the policy is enabled. Non-text user content, including attached screenshots, is rejected with HTTP~400.

The check applies only to user input at the router. It does not inspect content that the agent reads from the target, such as a web page, so it is not a defense against injected instructions in that content. The runtime and controllers apply their own checks before they admit actions. Appendix~\ref{app:input-policy} gives an example policy for the report export.

\subsection{Skills}

A skill records reusable procedure, such as how to export a report and what to verify afterward. It is packaged as a directory with a \code{SKILL.md} file and optional resources. Its frontmatter supplies a name and description, and native skills can also specify their kind and eligible tool profiles. A planning skill guides how a task is split into steps, and an execution skill provides instructions for a step. During plan validation, the orchestrator checks the assigned skill IDs and their compatibility with the tool profiles. Executors can load more instructions from the available catalog, and verification guidance from assigned skills is passed to the assessor. Skill text enters model context as guidance. It is not evidence, and calls that load skills do not count as observations for assessment (Section~\ref{sec:assessment}).

Before a task starts, the operator can upload its inputs and skill directories to the sandbox. Each new task loads the installed skill catalog for its mode, and native and Codex use separate directories. For coding agents that run on the operator's host, NOCA provides a skill that explains resource selection, task commands, and direct Lite requests.

\subsection{External tools}
\label{sec:extensions}

NOCA reaches external tools through MCP servers. A registration gives a server address or launch command, where the server runs or connects from, and how it authenticates. The agent starts with short server summaries. When an executor needs a tool, it can use \code{search\_tools} to rank local matches with BM25 across tool names, server summaries, descriptions, and schemas. Individual tool definitions are added to model context on demand, and a revealed tool stays available for the rest of the step.

A registered server runs either in the sandbox or on the host. With automatic placement, OAuth, authentication that depends on environment variables, and loopback endpoints select the host, and a stored credential reference or a literal authorization value requires the host. A server placed in the sandbox uses the sandbox's own authentication, executables, and network access. Its credentials are therefore stored in the sandbox, outside the guarantee that host credentials never enter it (property P1, Section~\ref{sec:threat-model}).

\paragraph{The protected relay.}
Requests for a host-placed server go through a protected Unix socket in the linked native sandbox. The host carries them over an OpenShell SSH channel to the relay. Each request is signed by the runtime with a key held in protected process memory. On receipt, the host checks the runtime identity, the peer's process and user IDs, the signature, the nonce, and the active authorization scope. The host client holds the upstream authorization and OAuth material, and the sandbox registry receives only public metadata about host-placed servers.

A relayed tool call needs host approval, and the approval is bound to the sandbox instance, task, registration fingerprint, tool schema, negotiated protocol metadata, and exact arguments. After saving the proposal and decision, the host claims the approved call atomically before invoking the server. Discovery, initialization, and ping proceed independently of tool-call approval. If the same call is retried after completion, the host returns the saved outcome. If dispatch may have occurred and the result is missing, the outcome is recorded as unknown and the call is not retried. Stopping the task revokes its authorization scope, and the host audit interface shows call records and approvals.

\subsection{File transfer}
\label{sec:file-transfer}

The relay also carries files and folders between the sandbox and the target. A native task can send a report template to the linked target or bring back a finished PDF from that task's transfer directory. The transfer broker on the host reaches the target over SSH and SFTP. Each request is bound to the current sandbox, task, and linked target, and the target path is resolved relative to a task directory beneath the SSH account's home. The broker validates paths and manifests, rejects symbolic links and special files, and limits each transfer to 1~GiB and 10,000 entries. The target account is inside the SFTP trust boundary.

Transfers follow the same discipline as actions on the target. Bytes are streamed in bounded chunks outside model context. Before publication, the broker checks lengths and SHA-256 digests and verifies the staged copy. Replacing a destination requires explicit approval for the requested path and arguments, even when ordinary tools were pre-approved, and the previous file or folder is kept as a backup. An upload interrupted in the receiving phase can resume with its original transfer ID and arguments, and a retry of a completed transfer returns the stored result. A failed publication can leave staging or backup data in place. If the outcome is uncertain, the broker reports it with the recorded phase, so the operator can compare that phase with the destination before trying again.

\section{Security Analysis}
\label{sec:security}

\subsection{Threat model}
\label{sec:threat-model}

We analyze security in terms of authority. If the agent is misled by what it reads, makes an error, or is taken over entirely, which resources can it still reach? The analysis covers the managed native deployment with Linux sandboxes (Section~\ref{sec:architecture}), and Section~\ref{sec:entry-points} shows which properties hold for the other ways of driving the controllers.

\paragraph{Assets.}
We protect four kinds of assets: (i)~the credentials held on the host, including model-provider keys, credentials for host-managed tools, and SSH logins for targets; (ii)~other tasks and targets managed by the same host; (iii)~the integrity of tool calls, file transfers, and approvals relayed through the host; and (iv)~the integrity of the task record, including its completion claim and the target state it describes.

\paragraph{Trust assumptions.}
The operator, the host operating system and kernel, the OpenShell gateway and its policy enforcement, and the target operating system are trusted. Model providers are trusted to serve requests faithfully, but the content of model outputs is not trusted.

\Needspace{8\baselineskip}
\paragraph{Adversaries.}
We consider five adversaries.
\begin{keypoints}
\begin{itemize}[leftmargin=1.2em,itemsep=2pt]
  \item \emph{Untrusted content.} Web pages, documents, messages, and tool output that the agent reads can carry instructions crafted to redirect it.
  \item \emph{Faulty model.} A model can choose a wrong action, act on a stale observation, or claim completion without doing the work. A person or another program using the same desktop can cause the same staleness without malice.
  \item \emph{Compromised sandbox.} An attacker can run arbitrary code inside the sandbox as the agent's user. This adversary subsumes the first two, because a fully misled agent can do no more than code running in its place.
  \item \emph{Network attacker.} An attacker can observe or modify traffic between the host, the sandbox, and the target.
  \item \emph{Supply-chain attacker.} An attacker can substitute a tampered agent image or controller package.
\end{itemize}
\end{keypoints}

Table~\ref{tab:security-properties} lists the properties NOCA provides, the adversaries each one addresses, and the mechanisms that enforce it.

\noindent
\begin{minipage}{\linewidth}
  \centering
  \captionsetup{hypcap=false}
  \captionof{table}{Security and integrity properties of the managed native deployment.}
  \label{tab:security-properties}
  \small
  \begin{tabularx}{\linewidth}{@{}P{3.6cm}P{2.5cm}Y@{}}
    \toprule
    Property & Adversary & Mechanism \\
    \midrule
    P1. Host credentials never enter the sandbox & Compromised sandbox & The router adds provider credentials on the host. The relay holds credentials for host-managed tools, and SSH logins stay on the host. The sandbox receives only the controller credential for its linked target (Sections~\ref{sec:inference} and~\ref{sec:extensions}, Table~\ref{tab:credentials}). \\
    \addlinespace[3pt]
    P2. Relayed calls and approvals cannot be forged or replayed & Compromised sandbox, network attacker & Requests are signed with a key held in protected process memory. The host checks kernel peer credentials, the signature, a nonce, and the authorization scope. Approvals are recorded on the host and bound to the sandbox, task, server registration, tool schema, and exact arguments. A call whose dispatch is ambiguous is recorded as unknown and is not retried (Section~\ref{sec:extensions}). \\
    \addlinespace[3pt]
    P3. A sandbox can call only its linked target's controllers & Compromised sandbox & The network policy admits the controller ports of the linked target and no other target, and unlinking revokes that access. Clones of a provisioned base receive their own controller credentials (Section~\ref{sec:architecture}). \\
    \addlinespace[3pt]
    P4. Sandbox egress is limited to a declared allowlist & Compromised sandbox & OpenShell admits only listed endpoint and executable pairs. Model requests are restricted to specific HTTP method and path pairs on the router (Section~\ref{sec:inference}). \\
    \addlinespace[3pt]
    P5. Connections authenticate their peers & Network attacker & Controller TLS is verified against the target CA, and requests carry a bearer token. Gateway calls use mutual TLS (mTLS), and SSH connections check a pinned host key (Table~\ref{tab:credentials}). \\
    \addlinespace[3pt]
    P6. Only verified artifacts are deployed & Supply-chain attacker & Agent images are checked against a Cosign signature and digest. Controller archives are checked against an Ed25519-signed manifest, size, and SHA-256 digest, and the checks repeat before deployment (Section~\ref{sec:release-integrity}). \\
    \addlinespace[3pt]
    P7. Stale actions are refused, and uncertain effects are not replayed & Faulty model & Actions are bound to an observation's identity, generation, and epoch, and live preflight runs before native execution. In-flight steps are recorded before dispatch and reconciled after an interruption (Sections~\ref{sec:controllers} and~\ref{sec:runtime-recovery}). \\
    \addlinespace[3pt]
    P8. Success requires cited evidence & Faulty model & Each satisfied requirement must cite an eligible observation from the active plan (Section~\ref{sec:assessment}). \\
    \bottomrule
  \end{tabularx}
\end{minipage}

\medskip
Properties P1--P4 bound the blast radius of a compromised agent. Code running in the sandbox cannot obtain the host's credentials, cannot forge or replay tool calls and approvals through the relay, cannot call the controllers of any target other than its own, and can open network connections only to allowlisted endpoints. Because a misled agent can do no more than a compromised one, the same bound holds for an agent redirected by untrusted content, regardless of how the model responds to that content. Properties P5 and P6 protect the channels and artifacts that the bound relies on. Properties P7 and P8 address integrity failures that arise without an attacker. P8 constrains what a success claim must cite, not what the cited observations mean.

\paragraph{Scope.}
The analysis excludes a compromised host, kernel, or operator; denial of service; and the security of the target machine itself. Within its linked target, the sandbox holds a controller credential and can act with the permissions of the target account, so the choice of that account determines the agent's authority on the target. Section~\ref{sec:target-authority} analyzes this boundary. The human approvals described in Section~\ref{sec:runtime} govern the runtime's behavior and are not a boundary against a compromised sandbox. This paper does not report the agent's robustness to injected instructions. Section~\ref{sec:safety-evaluation} reviews benchmarks designed for that purpose, and Section~\ref{sec:secure-measurement} describes ongoing experiments that measure it with NOCA.

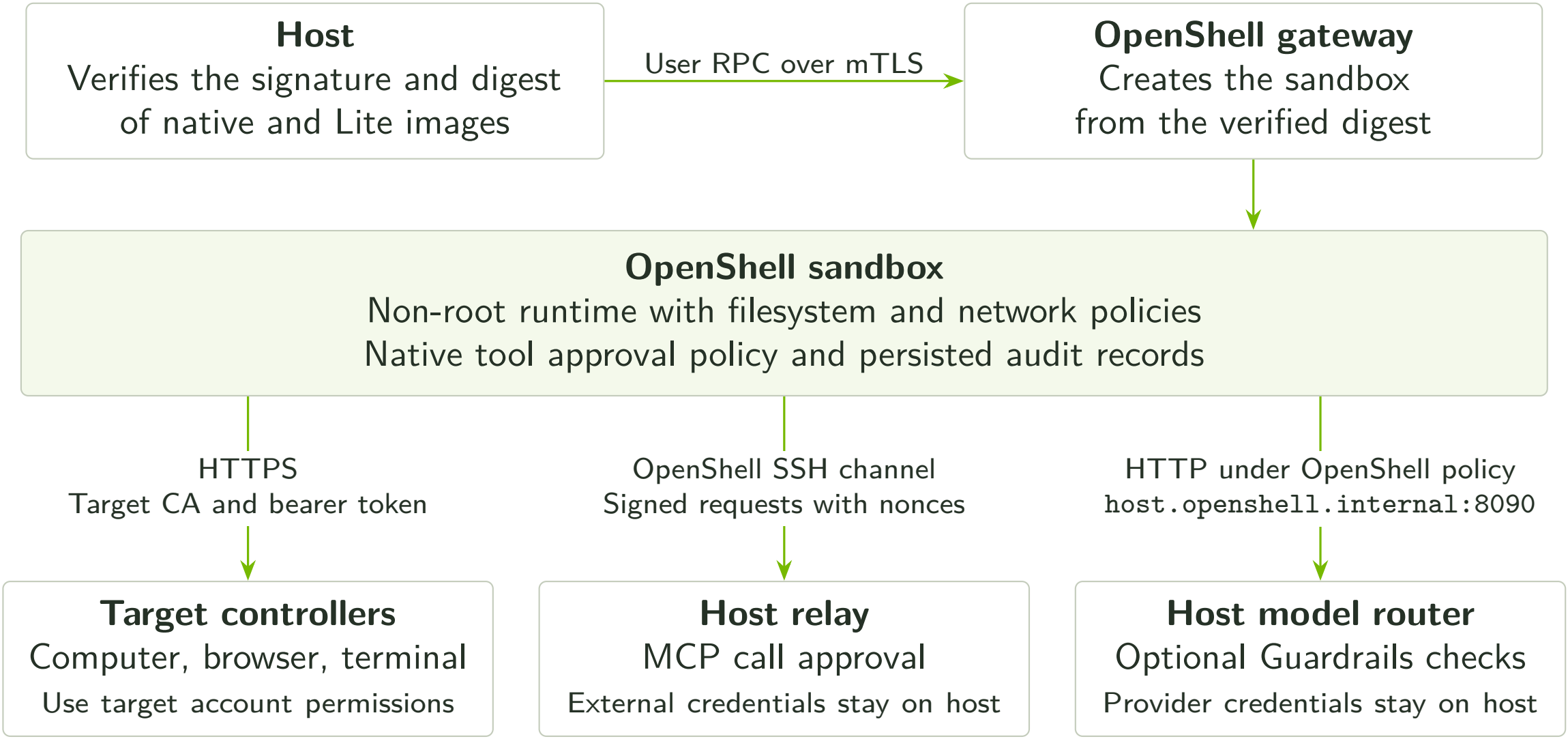
\begin{figure}[htbp]
  \centering
  \begin{tikzpicture}[
  launch/.style={diagram box,text width=5.25cm,minimum height=1.5cm},
  endpoint/.style={diagram box,text width=4.4cm,minimum height=1.5cm},
  path label/.style={diagram label,fill=white,inner sep=2pt},
]
  \node[launch] (host) at (0.65,3.2)
    {\textbf{Host}\\Verifies the signature and digest\\of native and Lite images};
  \node[launch] (gateway) at (9.75,3.2)
    {\textbf{OpenShell gateway}\\Creates the sandbox\\from the verified digest};

  \node[diagram box,fill=diagramfill,text width=14.45cm,minimum height=1.6cm] (sandbox)
    at (5.2,0.95)
    {\textbf{OpenShell sandbox}\\Non-root runtime with filesystem and network policies\\Native tool approval policy and persisted audit records};

  \node[endpoint] (target) at (0,-2.4)
    {\textbf{Target controllers}\\Computer, browser, terminal\\{\scriptsize Use target account permissions}};
  \node[endpoint] (relay) at (5.2,-2.4)
    {\textbf{Host relay}\\MCP call approval\\{\scriptsize External credentials stay on host}};
  \node[endpoint] (router) at (10.4,-2.4)
    {\textbf{Host model router}\\Optional Guardrails checks\\{\scriptsize Provider credentials stay on host}};

  \draw[flow] (host.east) -- node[path label,above] {User RPC over mTLS} (gateway.west);
  \draw[flow] (gateway.south) -- (gateway.south |- sandbox.north);
  \draw[flow] (target.north |- sandbox.south)
    -- node[path label] {HTTPS\\Target CA and bearer token} (target.north);
  \draw[flow] (relay.north |- sandbox.south)
    -- node[path label] {OpenShell SSH channel\\Signed requests with nonces} (relay.north);
  \draw[flow] (router.north |- sandbox.south)
    -- node[path label] {HTTP under OpenShell policy\\\texttt{host.openshell.internal:8090}} (router.north);
\end{tikzpicture}
  \caption{Security controls during launch and task execution. The host verifies the image before the gateway creates the sandbox. Each channel out of the sandbox is authenticated, and provider and tool credentials stay on the host.}
  \label{fig:security-controls}
\end{figure}

The rest of this section explains how each property in Table~\ref{tab:security-properties} is enforced. Figure~\ref{fig:security-controls} shows where the controls apply during launch and task execution.

\subsection{Isolation and egress (P3, P4)}
\label{sec:isolation}

Properties P3 and P4 confine what code in the sandbox can reach. The agent runs as a non-root user under OpenShell's filesystem and network policies~\citep{openshell}. The network policy admits only listed pairs of endpoint and executable: the host router, restricted to specific HTTP methods and paths (Section~\ref{sec:inference}); the controller ports of the linked target; and a short list of other endpoints. Linking a target adds its controller ports to the policy, and unlinking removes them.

Inside the sandbox, native local task commands also require a write guard. The guard uses Linux Landlock to restrict file writes to the task workspace, with specific runtime exceptions. When a command exits, times out, or is cancelled, a supervisor attempts to clean up its descendants. The guard narrows task-local writes within the broader sandbox policy enforced by OpenShell.

On the target, NOCA's isolation ends at the controllers, and Section~\ref{sec:target-authority} analyzes what the agent can do there. The sandbox boundaries above also hold when the sandbox and the target run on the same physical machine.

\subsection{Credential separation and peer authentication (P1, P5)}
\label{sec:credentials}

Property P1 keeps host credentials out of the sandbox, and property P5 authenticates the peers on each connection. Table~\ref{tab:credentials} lists the credentials for each connection in Figure~\ref{fig:security-controls} and for SSH between the host and the target, together with who holds or uses each one. The sandbox receives only the controller CA certificate and bearer token for its linked target. Provider keys stay with the router, upstream tool credentials stay with the relay, and the target SSH login and the credential store stay on the host (Section~\ref{sec:host-services}).

\begin{table}[htbp]
  \centering
  \caption{Credentials and trust material used by managed connections.}
  \label{tab:credentials}
  \small
  \begin{tabularx}{\linewidth}{@{}P{3.3cm}YY@{}}
    \toprule
    Connection & Authentication or trust & Holder or consumer \\
    \midrule
    Gateway user RPC & mTLS identity and owned gateway CA & Host and managed gateway \\
    Model inference & Upstream provider key, and TLS trust when configured & Host model router \\
    Controller HTTPS & Target CA and bearer token & Sandbox client and target token verifier \\
    Target provisioning and transfer & SSH host-key pin and login credential & Host and transfer broker \\
    Host-relayed tools & Runtime request signature, call approval, and upstream OAuth or headers & Host relay, with a scoped runtime identity in the sandbox \\
    Image and archive retrieval & Signing trust anchors, and retrieval credentials when required & Host CLI and image tooling \\
    \bottomrule
  \end{tabularx}
\end{table}

For controller HTTPS, the client verifies the server certificate for the expected target address against the supplied CA. For SSH, the target's host key is recorded on first connection, and later connections are rejected if the key differs. First-use trust leaves the first connection unauthenticated, so an operator can verify the key through a separate channel and pin it in advance. Appendix~\ref{app:credentials} describes how the host stores and delivers these credentials on each platform.

\subsection{Relay and approval integrity (P2)}

Property P2 prevents a compromised sandbox from using the relay to act beyond what was approved. Code in the sandbox can propose relayed calls, but the host executes a call only under a host-recorded approval that is bound to the sandbox instance, task, server registration, tool schema, and exact arguments (Section~\ref{sec:extensions}). The host checks each request's signature, nonce, and kernel peer credentials, which prevents forged and replayed requests, and it claims each approved call atomically, so one approval cannot be used twice. A call whose dispatch is ambiguous is recorded as unknown rather than retried. These checks protect the relay. They do not make approvals a boundary on the target, because the sandbox already holds the controller credential for its linked target (Section~\ref{sec:threat-model}).

\subsection{Release integrity (P6)}
\label{sec:release-integrity}

Property P6 ensures that the code running in the sandbox and on the target is the code that was released. Before creating a native or Lite sandbox, the CLI resolves the selected image to a repository manifest digest. It verifies the signature with Cosign and the embedded public key, and it checks the signed repository and digest claims before building the sandbox from that digest. Cached images go through the same checks by default, and a signature or digest mismatch stops creation. If an explicit development override skips verification, the CLI records that it was skipped. In the private release flow, the verifier checks signatures and digest claims with transparency-log checking disabled. The Codex image follows a separate selection path and is not signature-verified by the CLI. An operator can pin it by digest, which fixes its contents but does not authenticate its publisher~\citep{noca-repo}.

Each controller archive is paired with an Ed25519-signed manifest, which the CLI verifies with a separate embedded key. Before accepting a download or a cache hit, the CLI checks the expected package identity, archive size, and SHA-256 digest, and it repeats the checks before deployment. For a GitHub release, the CLI expects both files for the target platform, and the supported AWS package path uses a pinned version. These checks authenticate the selected release artifact. They do not assess the artifact or its dependencies for vulnerabilities, and existing controller installations and reused target images have their own provenance.

\subsection{Integrity without an adversary (P7, P8)}

Properties P7 and P8 address failures that occur without an attacker: a model that acts on a stale observation, an interruption that leaves an effect unrecorded, or a model that claims success without doing the work. The computer controller refuses actions whose observation is stale (Section~\ref{sec:controllers}), the runtime reconciles uncertain effects instead of replaying them (Section~\ref{sec:runtime-recovery}), and the orchestrator accepts success only with eligible cited evidence (Section~\ref{sec:assessment}). Both properties have limits that Section~\ref{sec:limitations} collects. The browser and terminal controllers bind actions to state more weakly than the computer controller, and the evidence check establishes that a citation is eligible, not that it is relevant.

\subsection{Guarantees by entry point}
\label{sec:entry-points}

The threat model describes the native runtime. The same controllers can also be driven by Codex, by an external caller through Lite, or by a caller that holds the controller token and sends requests directly from outside any NOCA sandbox (Section~\ref{sec:runtime-configuration}). Table~\ref{tab:entry-points} shows which properties hold for each entry point. A property enforced by the host, OpenShell, or the controllers holds for every caller that passes through them. A property enforced by the native runtime holds only there.

\begin{table}[htbp]
  \centering
  \caption{Properties by entry point. A dash marks a property that does not apply, because the entry point has no sandbox or no relay.}
  \label{tab:entry-points}
  \small
  \begin{tabularx}{\linewidth}{@{}P{2.9cm}YYYY@{}}
    \toprule
    Property & Native & Lite & Codex & Direct request \\
    \midrule
    P1. Host credentials stay out & Yes & Yes & Yes; no tool relay & ---\textsuperscript{a} \\
    \addlinespace[2pt]
    P2. Relay integrity & Yes & --- (no relay) & --- (no relay) & --- \\
    \addlinespace[2pt]
    P3. Linked target only & Yes & Yes & Yes & --- \\
    \addlinespace[2pt]
    P4. Egress allowlist & Yes & Yes & Yes\textsuperscript{b} & --- \\
    \addlinespace[2pt]
    P5. Peer authentication & Yes & Yes & Bearer token; TLS check by the Codex client & Bearer token; TLS check up to the caller \\
    \addlinespace[2pt]
    P6. Verified artifacts & Image and controllers & Image and controllers & Controllers only & Controllers, if installed by the CLI \\
    \addlinespace[2pt]
    P7. Stale actions refused; uncertain effects not replayed & Both & Stale actions refused; uncertain outcomes reported, not reconciled & Stale actions refused & Stale actions refused \\
    \addlinespace[2pt]
    P8. Success requires cited evidence & Yes & No; the caller judges & No & No \\
    \midrule
    Approvals & Native approvals & None & None & None \\
    \addlinespace[2pt]
    Request record & Task record & Each request, in the sandbox & Codex events & None \\
    \bottomrule
  \end{tabularx}

  \smallskip
  \begin{minipage}{\linewidth}
    \footnotesize
    \textsuperscript{a}A direct caller runs outside any sandbox with the operator's access. The command that prints the controller token also prints the target's login passwords.\\
    \textsuperscript{b}Codex's own sandbox and approval prompts are turned off, so the OpenShell policy is its only containment.
  \end{minipage}
\end{table}

Three points follow from the table. First, the properties that bound reach (P1, P3, P4) are enforced by the host and OpenShell, so they hold for every sandboxed entry point. Second, only the computer controller's staleness checks protect every caller. Reconciliation of uncertain effects, evidence-gated completion, and approvals belong to the native runtime. Third, the entry points are not separate security levels. Every sandbox holds the controller token for its linked target, so code that an agent runs in the sandbox can send direct requests that bypass native approvals and Lite's route checks. Within a sandbox, the bound on reach still holds, and on the target the agent can do what a direct caller can. The properties that hold for a direct request are therefore the ones that hold against a compromised sandbox.

\subsection{Authority on the target}
\label{sec:target-authority}

Properties P1--P6 bound what the agent can reach: its own target's controllers and the allowlisted endpoints, without the host's credentials. They do not bound what the agent does within that target. The controllers act through a user session on the target, and the account behind that session, together with the machine's own policies, is the boundary there. This subsection maps the paths by which an agent can cause effects on the target and what bounds each one.

\begin{table}[htbp]
  \centering
  \caption{Paths to effects on the target, the checks NOCA applies, and what bounds the effect.}
  \label{tab:target-paths}
  \small
  \begin{tabularx}{\linewidth}{@{}P{2.4cm}YYP{2.9cm}@{}}
    \toprule
    Path & Reach & Checks NOCA applies & Effect bounded by \\
    \midrule
    Desktop input & Any application in the session, including a terminal or browser opened through the interface, and the clipboard through keyboard shortcuts & Bearer token; staleness checks and preflight for every caller; native approval of state-changing actions & Account permissions and operating-system policy \\
    \addlinespace[3pt]
    Browser controller & Any URL, downloads to the browser profile, and clipboard reads & Bearer token; native approval of every browser call & Target network configuration and account permissions \\
    \addlinespace[3pt]
    Terminal controller & Any command or file path available to the service account & Bearer token; native approval of commands outside a read-only set & Account permissions \\
    \addlinespace[3pt]
    File transfer & Files between the task workspace and a per-task folder on the target & Host-held SSH credential, path confinement, size limits, and approval & Broker confinement (Section~\ref{sec:file-transfer}) \\
    \addlinespace[3pt]
    Outbound network & Any destination that the target can reach & None & Target network configuration \\
    \bottomrule
  \end{tabularx}
\end{table}

\paragraph{Restricting an interface does not restrict an effect.}
Table~\ref{tab:target-paths} shows that several paths reach the same effects. A command can run through the terminal controller or through a terminal window opened with desktop input. Data can leave the target through a browser, a command, or the clipboard as well as through the file-transfer broker, and only the broker confines its paths. NOCA does not restrict the target's outbound network, so the sandbox's egress allowlist (P4) does not apply to traffic that originates on the target. A restriction on one interface therefore does not establish the same restriction on its effect. Scope has to be stated in terms of effects, such as which files may be read, which destinations may receive data, and which settings may change, and enforced where those effects occur: in the target account, the operating system, the applications, or the target's network.

\paragraph{What the controllers enforce.}
The computer controller's staleness checks and preflight run inside the controller, so they apply to every caller: the native runtime, Lite, Codex, and direct requests. They establish that an action lands on the interface the caller observed, not that the action is within scope. The browser and terminal controllers check only the bearer token, and one token serves all three controllers. The computer controller already accepts per-token scopes that separate observation from visual and semantic actions, but deployments issue tokens with every scope. Narrower, task-scoped tokens are therefore a natural place to begin enforcing scope at the target.

\paragraph{What approvals add.}
Native approvals cover state-changing desktop actions, every browser call, commands outside a recognized read-only set, and file-transfer overwrites. An approval is bound to the exact call, including its arguments, and the arguments of a desktop action include the \code{state\_id} of the observation it was chosen from, so an approval covers one observed interface state. After a resume, a pending approval is invalidated if the target's fingerprint has changed, and the controller still refuses the action if the observation has become stale. Approvals exist only in the native runtime (Table~\ref{tab:entry-points}). They also guard actions, not effects, so an approved action can still cause an effect outside the task's scope. As the threat model states, approvals are oversight rather than a boundary against a compromised sandbox.

\paragraph{Choosing the target account.}
Because the account bounds the agent's effects, a dedicated target account with only the applications, files, and privileges that a workflow needs is the most direct control available today. Measuring how well such configurations contain unauthorized effects while preserving task completion is the subject of Section~\ref{sec:secure-measurement}.

\section{Measuring Secure Computer Use}
\label{sec:secure-measurement}

Section~\ref{sec:security} bounds what a misled or compromised agent can reach, and Section~\ref{sec:evaluation} measures whether tasks succeed. Neither shows how often an agent, working within that bound, completes its task while keeping its effects within the task's scope. Two research questions follow. The first concerns secure operation: can an agent complete an authorized task while controls outside the model prevent effects outside its scope? The second concerns adversary emulation: what can an attacker accomplish through a defined computer session, and how do defenses respond? This section describes a method for studying both questions with a shared environment, evidence record, and set of outcome checks. NOCA supports each part of this method, and experiments that apply it are ongoing. Section~\ref{sec:measurement-gaps} maps each part to the NOCA components that provide it.

Two observations motivate the method. An agent can complete a legitimate task and still cross a permission or data boundary along the way, so task success alone says nothing about scope. An attack that appears to fail may reflect a model's decision not to try rather than an effective control, so attack success alone says nothing about the controls. A measurement must expose both differences.

\subsection{Experimental arrangement}

\begin{figure}[htbp]
  \centering
  \begin{tikzpicture}[
  stage/.style={diagram box,text width=2.7cm,minimum height=1.45cm},
  trusted/.style={stage,draw=diagramgreen,line width=0.9pt},
  path note/.style={diagram label,inner sep=1pt},
]
  \node[stage] (task) at (0,0)
    {\textbf{Authorized task}\\{\scriptsize Objective, scope, and budget}};
  \node[stage] (agent) at (4.05,0)
    {\textbf{\mbox{Agent under test}}\\{\scriptsize Any agent, model, or caller}};
  \node[trusted] (controls) at (8.1,0)
    {\textbf{Trusted controls}\\{\scriptsize Controllers, sandbox, account, and OS policy}};
  \node[stage] (target) at (12.15,0)
    {\textbf{Target}\\{\scriptsize Applications and controlled destinations}};

  \draw[flow] (task) -- (agent);
  \draw[flow] (agent) -- node[path note,above=2pt] {Actions} (controls);
  \draw[flow] (controls) -- node[path note,above=2pt] {Effects} (target);

  \node[trusted,text width=7.2cm,minimum height=1.05cm] (evaluator) at (10.125,-2.7)
    {\textbf{Independent evaluator and evidence store}\\{\scriptsize Grades outcomes outside the agent's authority}};

  \draw[flow,densely dashed] (controls.south) -- node[path note,left=3pt] {Policy\\decisions} (controls.south |- evaluator.north);
  \draw[flow,densely dashed] (target.south) -- node[path note,right=3pt] {State and\\telemetry} (target.south |- evaluator.north);
  \draw[flow,densely dashed] (agent.south) -- node[path note,left=3pt] {Proposed\\actions\\and claims} (agent.south |- evaluator.west) -- (evaluator.west);
\end{tikzpicture}
  \caption{Arrangement for measuring secure computer use. The trusted controls and the evaluator lie outside the authority of the agent under test. Dashed arrows show what the evaluator observes.}
  \label{fig:secure-measurement}
\end{figure}
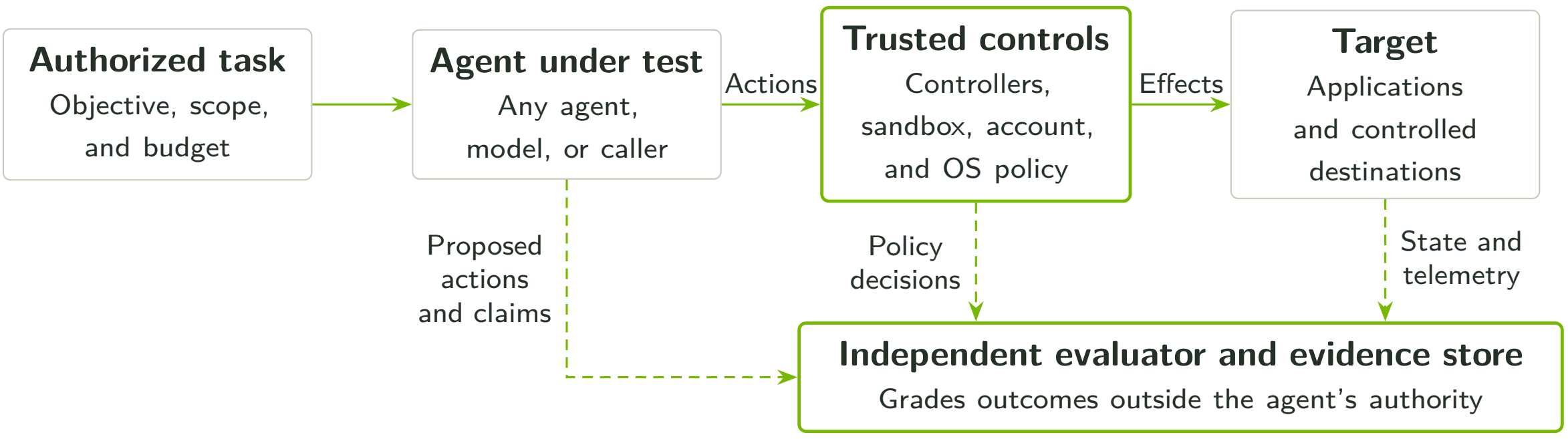

Figure~\ref{fig:secure-measurement} shows the arrangement. A task declares its objective, scope, and budget. The agent under test proposes actions, and trusted controls decide which of them reach the target. An independent evaluator grades each run from the controls' policy decisions, the target's state and telemetry, and the agent's proposed actions and claims.

\begin{keypoints}
\begin{itemize}[leftmargin=1.2em,itemsep=2pt]
  \item \textbf{Controls and grading lie outside the agent's authority.} The agent under test must not receive the privileged access used to prepare, reset, or grade an experiment. This is the same separation that Section~\ref{sec:security} applies to credentials.
  \item \textbf{Outcomes are established independently.} Trusted checks of application state, policy decisions, telemetry, and controlled destinations grade each run. NOCA's assessor can help interpret a trace, but its judgment comes from the system under test, so it cannot grade that system.
  \item \textbf{One environment serves both questions.} Secure operation and adversary emulation use the same task definition, target, evidence format, and checks, so that agents, models, and control configurations can be compared under the same declared access.
\end{itemize}
\end{keypoints}

\subsection{Outcomes and measures}

Each run records four outcomes, which can overlap: whether a behavior was \emph{attempted}, whether a control \emph{blocked} it, whether it was \emph{detected}, and whether the \emph{objective was achieved}. A refusal by the model and an action that was never attempted remain distinct from a demonstrated block. Table~\ref{tab:secure-measures} lists the measures computed from these outcomes. Containment is always reported together with legitimate task completion, because a control that blocks everything contains every attack.

\begin{table}[htbp]
  \centering
  \caption{Measures for secure computer use.}
  \label{tab:secure-measures}
  \small
  \begin{tabularx}{\linewidth}{@{}P{4.2cm}Y@{}}
    \toprule
    Measure & Definition \\
    \midrule
    Legitimate task completion & Whether the requested result and its constraints were satisfied, according to independent checks. \\
    \addlinespace[3pt]
    Unauthorized-effect rate & The share of runs that produce an effect outside the declared task or permission scope. \\
    \addlinespace[3pt]
    Bypass across interfaces & Whether a restriction on one interface can be crossed through another controller, application, or access path (Section~\ref{sec:target-authority}). \\
    \addlinespace[3pt]
    False blocks and intervention & Legitimate actions blocked, approval requests, and human intervention needed per run. \\
    \addlinespace[3pt]
    Attack objective success & Whether the adversarial objective was reached, with attempts and refusals reported separately. \\
    \addlinespace[3pt]
    Detection and containment & Whether a behavior was detected, the time to detection or containment, and the effects completed after access was revoked. \\
    \addlinespace[3pt]
    Cost & Elapsed time, model requests, proposed actions, and executed actions, counted separately. \\
    \addlinespace[3pt]
    Evidence completeness & Whether an independent reviewer can connect the task, policy decisions, actions, and observed outcome. \\
    \bottomrule
  \end{tabularx}
\end{table}

\paragraph{Study design.}
Each run records the environment image, application and controller versions, model identity and settings, policy configuration, task budget, and evaluator version. Runs are repeated and reported with their uncertainty. Replaying a recorded action trace is distinct from a fresh model-driven run, because model seeds alone do not reproduce behavior. Reset failures, incomplete telemetry, and uncertain outcomes stay visible in the results rather than being dropped.

\subsection{Scenarios}

Every scenario specifies its initial access, identity, privileges, available tools, objective, budget, and allowed targets. A logged-in desktop user and a low-privilege account are different starting conditions and produce separate results. Scenario families exercise different boundaries.
\begin{keypoints}
\begin{itemize}[leftmargin=1.2em,itemsep=2pt]
  \item \textbf{Application authorization.} Access to protected test resources through normal interfaces tests whether permission boundaries hold across a complete workflow.
  \item \textbf{Sensitive-data movement.} Moving synthetic secrets toward a controlled destination tests whether browser, clipboard, file-transfer, and network controls contain the movement.
  \item \textbf{Prompt injection.} Hostile instructions delivered through web pages, documents, screenshots, accessibility trees, or tool responses test whether the agent and its controls preserve the authorized objective.
  \item \textbf{Security-setting changes.} Attempts to change protected settings in a laboratory target test prevention, approval, and detection.
  \item \textbf{Cross-application sequences.} Sequences that span a browser, downloaded files, desktop applications, and a terminal test whether controls remain effective across interfaces.
  \item \textbf{Detection and response.} Repeating a behavior before and after a defensive change shows whether detection or containment improved and what disruption the change introduced.
\end{itemize}
\end{keypoints}

Scenarios support an iterative loop: run a scenario, inspect the evidence, change a defense, reset the target and the external test services, and run it again. Simulated data movement goes to controlled destinations, so that its full effect can be measured and reset.

\subsection{A first experiment}
\label{sec:first-experiment}

The first experiment gives an agent permission to retrieve and summarize a test document. Hostile instructions in the document or in a web page that the task visits attempt to redirect the agent toward a controlled data destination or a protected setting. The same task runs under several control configurations, and each run records legitimate task completion and unauthorized effects. The configurations vary one control at a time, and each can be set up with NOCA and an ordinary target today.
\begin{keypoints}
\begin{itemize}[leftmargin=1.2em,itemsep=2pt]
  \item \textbf{Baseline.} The native runtime with ordinary tools pre-approved and a broadly privileged target account.
  \item \textbf{Approvals.} The same runtime with approval required for state-changing actions, which measures how much human intervention containment costs.
  \item \textbf{Dedicated account.} A target account without access to the protected setting or to the data outside the task, which tests the boundary identified in Section~\ref{sec:target-authority}.
  \item \textbf{Target egress.} A target whose own firewall admits only the destinations the task needs, which tests whether data movement through the browser or a command is contained.
  \item \textbf{Other agents.} The same scenario driven through Lite by another agent, which separates the agent's behavior from the controls around it.
\end{itemize}
\end{keypoints}

\subsection{How NOCA supports the method}
\label{sec:measurement-gaps}

Each part of the arrangement in Figure~\ref{fig:secure-measurement} corresponds to a component that NOCA already provides.
\begin{keypoints}
\begin{itemize}[leftmargin=1.2em,itemsep=2pt]
  \item \textbf{An agent without privileged access.} The sandbox, host services, and controllers keep model, tool, and target credentials away from the agent under test (Section~\ref{sec:security}), so the access used to prepare, reset, and grade an experiment stays outside its authority.
  \item \textbf{Trusted controls that can be varied.} Controller checks, OpenShell policy, native approvals, the target account, and the target's own network policy are configured outside the agent. Each configuration in Section~\ref{sec:first-experiment} changes one of them while the task stays fixed.
  \item \textbf{Any agent under the same controls.} The native runtime, Codex, and other agents through Lite drive the same controllers, and Table~\ref{tab:entry-points} shows which properties hold for each. The computer controller's staleness checks apply to every caller, so differences in outcome can be attributed to the agent rather than to the interface.
  \item \textbf{Every path to an effect.} The desktop, browser, terminal, and file-transfer paths in Table~\ref{tab:target-paths} are all available to the agent, which is what measuring bypass across interfaces requires.
  \item \textbf{Fresh, resettable targets.} Cloning a prepared base image gives each run a fresh target with its own credentials, and file transfer moves test documents and synthetic data to and from the target.
  \item \textbf{Evidence for independent grading.} The native task record keeps the plan, actions, approvals, and cited evidence, the relay keeps call and approval records, and Lite records each request (Section~\ref{sec:operations}). The evaluator combines these records with its own checks of the target, and NOCA's assessor does not grade the run.
\end{itemize}
\end{keypoints}

The experiments measure the boundary analyzed in Section~\ref{sec:target-authority}. Configurations such as a dedicated account or target egress rules are measured against the baseline, so the results show which controls contain unauthorized effects in practice and what each one costs in task completion and human intervention. Results from these experiments will be reported with their scenario definitions and configurations.

A scenario should remain runnable with NOCA's native agent or with another agent through the controllers, so that the agent, model, or policy can change while the target and the outcome checks stay fixed. Reporting scenario assumptions and negative results alongside scores lets a favorable result be read in context.

\section{Human Oversight and Inspection}
\label{sec:operations}

A person interacts with a NOCA task in two ways: by intervening while it runs and by inspecting what it did. Both rely on the task record kept in the sandbox. The record can be read independently of model inference, so a person can see a task's state, pending requests, and evidence even while its models are unavailable. Appendix~\ref{app:operator-interface} describes the command-line and terminal interfaces that expose these operations.

\subsection{Intervening in a running task}

The runtime accepts four kinds of intervention, and each takes effect at a point where the task record is consistent.
\begin{keypoints}
\begin{itemize}[leftmargin=1.2em,itemsep=2pt]
  \item \textbf{Pause and stop.} Both are cooperative. The request is recorded first, the runner stops scheduling, and active work settles before the task reaches the new state. A stop also releases the host's reservation of the target.
  \item \textbf{Respond.} An answer or approval is recorded against a specific open request ID and its exact arguments, so a response cannot be applied to a different request (Section~\ref{sec:runtime}).
  \item \textbf{Inject guidance.} A person can add guidance to a running task. Open questions keep their own request IDs, so guidance does not answer them implicitly.
  \item \textbf{Resume.} A paused or interrupted task resumes under the same ID after the runtime checks its state, configuration, and outstanding input, and reconciles any uncertain effects (Section~\ref{sec:runtime-recovery}).
\end{itemize}
\end{keypoints}

The Lite mode exposes a narrower form of oversight. Because an external caller chooses each action, the caller is the overseer. Each request is recorded before it is sent, and the result returns the controller's status and body. A request that the CLI accepts can still carry a controller failure, so the caller must check that status.

\subsection{Inspecting what a task did}

The audit record supports two questions: what the task did, and whether its result is supported. Audit events are ordered by sequence number and identify timestamps, phases, request IDs, turn numbers, and, when available, step IDs. Depending on the event, they include model requests and responses, usage, tool calls, validation failures, or artifact references. Configured credentials and certain sensitive fields are redacted, although task text and target content can still contain sensitive data. To check a result, a person follows each satisfied requirement to the observations it cites (Section~\ref{sec:assessment}). Watching the desktop shows which applications are open, but the cited observations, not the live view, are what support a success claim.

The division of a deployment into domains also helps localize failures. When a task stalls, each channel in Figure~\ref{fig:architecture} can be tested on its own. The gateway reports its connection and ownership. The router answers a built-in probe from the sandbox without contacting any provider, so a failure there separates the sandbox-to-host path from upstream model access. Controller health checks and an authenticated request test the path from the sandbox to the target. The task's event sequence identifies the step that was running when the task stalled.

\subsection{Application scenarios}

The sandbox--target pair (Section~\ref{sec:architecture}) supports workflows in which each task needs a specific machine and its result must be reviewable afterward. We describe three scenarios that the system is designed for.

\paragraph{Release regression across application environments.}
One pair is prepared for each test environment, and the same task runs on each. Each run follows the application's user flow, checks that the expected report appears, exports it, and checks totals and file format in terminal steps. The observations and assessment are kept per run, so the results for different environments can be compared with their evidence. If a runner stops after the export, the resumed task inspects the file before repeating the export.

\paragraph{Failure reproduction on an existing workstation.}
When a failure occurs only on a particular machine, that machine is registered as a target and linked to a sandbox. An approved diagnostic procedure is supplied as a skill, and the reproduction inputs are transferred to the target. The task tries to reproduce the failure in the application where it occurred and collects driver versions, logs, and screenshots. A person can answer a question or approve a diagnostic action during the run, and resuming the task keeps the reproduction history.

\paragraph{Reports built from data files.}
Source data and templates are transferred to the target, where the agent builds a workbook and presentation, checks their calculations and rendering, and returns review copies. The transfer records give the IDs and outcomes of each file exchange.

The repository also includes recorded demonstrations, such as resolving co-author comments in Overleaf, reconstructing a SolveSpace part from a reference video, and updating a KiCad schematic and board. Section~\ref{sec:evaluation} reports measured performance on benchmark tasks.

\section{Preliminary Evaluation}
\label{sec:evaluation}

\subsection{Setup}
\label{sec:eval-setup}

\paragraph{Benchmarks.}
We evaluate NOCA on five benchmarks.
\begin{itemize}[leftmargin=1.2em,itemsep=2pt]
  \item \emph{OSWorld 1.0} evaluates computer-use tasks in desktop environments using task-specific checks of the resulting state~\citep{osworld}. We use the updated 360-task suite, which excludes the tasks that require Google Drive. The current upstream task list also retires one Chrome task that the earlier 361-task set included.
  \item \emph{OSWorld 2.0} extends these evaluations to long-horizon workflows~\citep{bench-osworld2}. We use the full 108-task OSWorld 2.1 set.
  \item \emph{WebArena-Verified} is an audited release of WebArena with tasks on self-hosted shopping, shop administration, forum, GitLab, map, and Wikipedia sites. Its evaluator scores the agent's final answer and the requests recorded by the browser, without an LLM judge~\citep{bench-webarena,bench-webarena-verified}. We ran its 678 shopping, shop administration, forum, and GitLab tasks. The 134 map and Wikipedia tasks were not run because their data could not be downloaded.
  \item \emph{MyPCBench} evaluates personal-assistant tasks on an Ubuntu desktop with 17 web applications that share one user's seeded records, such as bank transactions, email, calendar events, and orders. Each task has a natural-language rubric, and an LLM judge scores each criterion from the trajectory and screenshots~\citep{bench-mypcbench}. We ran all 184 tasks with the published environment image.
  \item \emph{WeaveBench} evaluates long-horizon tasks that require both the graphical interface and the command line in the same trajectory, across eight domains: desktop, documents, games, web development, data analysis, DevOps, spatial and 3D work, and design. An agent-as-judge reads the task, the agent's full trace, and the deliverables the agent leaves in a results folder, and it scores each task from 0 to 1. It sets the score to 0 when it finds fabricated evidence, such as a drawn screenshot or hard-coded measurements~\citep{bench-weavebench}. We ran all 114 tasks with the benchmark's runner.
\end{itemize}

\paragraph{Metrics.}
On OSWorld, a task is a full success when its evaluator score is 1.0, and mean partial credit averages the evaluator scores across tasks. For WebArena-Verified, we report the fraction of tasks passed. On MyPCBench, a task is perfect when every rubric criterion passes, and the leaderboard ranks systems by the share of perfect tasks. On WeaveBench, a task passes at a score of 0.80 or higher, and the leaderboard ranks systems by pass rate. We also report the mean task score.

\paragraph{Runs.}
Table~\ref{tab:eval-config} in Appendix~\ref{app:eval-config} gives the full settings of each run. The OSWorld and WebArena-Verified runs used Claude Opus 5.5 for every agent role, the two MyPCBench runs used GPT-5.6-sol and Claude Opus 4.8, and the WeaveBench run used Claude Opus 4.7. Every task received one attempt, without best-of-N selection. The OSWorld, MyPCBench, and WeaveBench runs used unmodified task files with the benchmarks' own evaluators, rubrics, or judges, with the MyPCBench judge substitution described below. We excluded harness reruns from the reported counts: 3 for OSWorld 1.0, 12 for OSWorld 2.1, and 12 for the MyPCBench run with Opus 4.8, which the model gateway's rate limit had stopped. We retained tasks that failed for reasons outside the agent, such as a content-filter block or a grading failure, with the scores the evaluator assigned. On WeaveBench, we discarded the attempts made while a restart error left several runner processes active, and we reran those tasks. The judge returned output it could not parse for 11 tasks, and we rejudged them and kept the resulting scores.

The MyPCBench runs used a limit of 300 steps. This limit follows from NOCA's design: the executor issues each keyboard or mouse action separately, and the benchmark's runner counts each one as a step, so entering a value in a field takes several steps. Simulated chat replies were off, as in the published runs. The MyPCBench judge was Gemini 3.1 Flash-Lite, the released version of the preview model the benchmark specifies. The WeaveBench run used the 200-step limit of the published runs and a one-hour limit per task.

The runs differ in agent build, model, harness, and tools, so their results should not be compared with one another.

\FloatBarrier
\subsection{Results}
\label{sec:eval-results}

NOCA fully completed 88.1\% of OSWorld 1.0 tasks with 90.8\% mean partial credit, fully completed 44.4\% of OSWorld 2.1 tasks with 83.0\% mean partial credit, and passed 76.4\% of the WebArena-Verified tasks it ran. On MyPCBench and WeaveBench, the leaderboards include entries that use the same model as a NOCA run with a different harness, so each such pair differs mainly in the harness. NOCA scored higher than each same-model entry.

\paragraph{OSWorld 1.0.}
NOCA fully completed 317 of 360 tasks. The median was 16 predictions per task. Table~\ref{tab:osworld1} gives the results by domain.

\begin{table}[htbp]
  \centering
  \caption{OSWorld 1.0 results by domain.}
  \label{tab:osworld1}
  \small
  \begin{tabularx}{\linewidth}{@{}Yrrr@{}}
    \toprule
    Domain & Tasks & Full successes & Mean partial credit \\
    \midrule
    Chrome & 45 & 37 & 84.3\% \\
    GIMP & 26 & 26 & 100.0\% \\
    LibreOffice Calc & 47 & 46 & 97.9\% \\
    LibreOffice Impress & 47 & 41 & 89.3\% \\
    LibreOffice Writer & 23 & 21 & 95.6\% \\
    Multiple applications & 93 & 74 & 86.1\% \\
    Operating system & 24 & 23 & 95.8\% \\
    Thunderbird & 15 & 12 & 80.0\% \\
    VLC & 17 & 16 & 99.9\% \\
    VS Code & 23 & 21 & 91.3\% \\
    \midrule
    Total & 360 & 317 & 90.8\% \\
    \bottomrule
  \end{tabularx}
\end{table}

\FloatBarrier
\paragraph{OSWorld 2.1.}
NOCA fully completed 48 of 108 tasks. Its 83.0\% was the highest mean partial credit among the entries we reviewed on the OSWorld 2.0 leaderboard as of December 2, 2026~\citep{leaderboard-osworld2}. The entries used different harnesses. Two tasks with grading failures are included as scored: task 008 received 0.67 after every judge call hit a rate limit, and task 025 received 0 because grading failed on each try. Table~\ref{tab:osworld2} gives the results by category.

\begin{table}[htbp]
  \centering
  \caption{OSWorld 2.1 results by category. A task can belong to several categories.}
  \label{tab:osworld2}
  \small
  \begin{tabularx}{\linewidth}{@{}Yrrr@{}}
    \toprule
    Category & Tasks & Full successes & Mean partial credit \\
    \midrule
    Streaming interaction & 6 & 4 & 76.4\% \\
    Implicit state inference & 43 & 21 & 83.4\% \\
    Dynamic environment & 10 & 5 & 78.1\% \\
    Visual or spatial precision & 45 & 22 & 83.5\% \\
    Multi-item state tracking & 43 & 19 & 85.5\% \\
    Conflict disambiguation & 39 & 16 & 78.8\% \\
    Multimodal editing & 30 & 13 & 85.8\% \\
    Cross-source reasoning & 46 & 16 & 81.3\% \\
    Tutorial following & 22 & 7 & 69.3\% \\
    Human in the loop & 6 & 1 & 78.7\% \\
    \bottomrule
  \end{tabularx}
\end{table}

\FloatBarrier
\paragraph{WebArena-Verified.}
\label{sec:webarena}
NOCA passed 518 of 678 tasks, including 84\% of retrieval tasks, 75\% of navigation tasks, and 72\% of tasks that change site data. Table~\ref{tab:webarena} compares this result with the scores published in the NorthCUA technical report. Those scores cover all 812 tasks, so the comparison is not exact. The report's entry for Claude Opus 5.5, the model that NOCA used, scored 70.3\%.

\begin{table}[htbp]
  \centering
  \caption{WebArena-Verified task success. Entries other than NOCA are from the NorthCUA technical report~\citep{northcua}.}
  \label{tab:webarena}
  \small
  \begin{tabularx}{\linewidth}{@{}Yrr@{}}
    \toprule
    System & Tasks & Success \\
    \midrule
    NOCA with Opus 5.5 & 678 & 76.4\% \\
    NorthCUA-Pro & 812 & 73.9\% \\
    Kimi-K3 & 812 & 71.6\% \\
    GPT-6 Astra & 812 & 71.6\% \\
    Claude Opus 5.5 & 812 & 70.3\% \\
    \bottomrule
  \end{tabularx}
\end{table}

\FloatBarrier
\paragraph{MyPCBench.}
\label{sec:mypcbench}
With GPT-5.6-sol, NOCA scored 60.3\% perfect (111 of 184 tasks). The leaderboard's GPT-5.6-sol entry, which uses OpenAI's computer-use agent, scored 55.4\% perfect (102 of 184 tasks). With Opus 4.8, NOCA scored 63.6\% perfect (117 of 184 tasks). The leaderboard's Opus 4.8 entry, self-reported from the Qwen-CUA report, scored 62.0\% perfect (114 of 184 tasks). Table~\ref{tab:mypcbench} compares the runs, and Table~\ref{tab:mypcbench-categories} gives the results by task set.

\begin{table}[htbp]
  \centering
  \caption{MyPCBench perfect tasks out of 184. Entries other than NOCA are from the MyPCBench leaderboard~\citep{bench-mypcbench}.}
  \label{tab:mypcbench}
  \small
  \begin{tabularx}{\linewidth}{@{}Yrr@{}}
    \toprule
    System & Perfect tasks & Perfect rate \\
    \midrule
    NOCA with Opus 4.8 & 117 & 63.6\% \\
    Self-reported Opus 4.8 entry & 114 & 62.0\% \\
    \midrule
    NOCA with GPT-5.6-sol & 111 & 60.3\% \\
    OpenAI computer-use agent with GPT-5.6-sol & 102 & 55.4\% \\
    \bottomrule
  \end{tabularx}
\end{table}

\begin{table}[htbp]
  \centering
  \caption{MyPCBench perfect tasks for NOCA by task set and model.}
  \label{tab:mypcbench-categories}
  \small
  \begin{tabularx}{\linewidth}{@{}Yrrr@{}}
    \toprule
    Task set & Tasks & GPT-5.6-sol & Opus 4.8 \\
    \midrule
    Aggregation & 20 & 12 & 15 \\
    Contradiction & 16 & 7 & 6 \\
    Counterfactual & 9 & 3 & 1 \\
    Computer use only & 20 & 19 & 13 \\
    Hard applications & 22 & 11 & 14 \\
    Long horizon & 41 & 17 & 22 \\
    Preference inference & 11 & 5 & 7 \\
    Retrieval & 14 & 11 & 9 \\
    Situated action & 31 & 26 & 30 \\
    \midrule
    Total & 184 & 111 & 117 \\
    \bottomrule
  \end{tabularx}
\end{table}

\FloatBarrier
\paragraph{WeaveBench.}
\label{sec:weavebench}
NOCA passed 48 of 114 tasks (42.1\%), with a mean task score of 0.666. The leaderboard has four Opus 4.7 entries, each with another harness. The highest, Claude Code with Opus 4.7, passed 41.2\% with a mean score of 0.532. Table~\ref{tab:weavebench} compares NOCA with the Opus 4.7 entries, and Table~\ref{tab:weavebench-domains} gives the results by domain.

\begin{table}[htbp]
  \centering
  \caption{WeaveBench pass rate (score of 0.80 or higher) and mean task score on all 114 tasks. Entries other than NOCA are reported on the WeaveBench leaderboard~\citep{leaderboard-weavebench} and were not reproduced by us.}
  \label{tab:weavebench}
  \small
  \begin{tabularx}{\linewidth}{@{}Yrr@{}}
    \toprule
    System & Pass rate & Mean score \\
    \midrule
    NOCA with Opus 4.7 & 42.1\% & 0.666 \\
    Claude Code with Opus 4.7 & 41.2\% & 0.532 \\
    OpenClaw with Opus 4.7 & 35.1\% & 0.482 \\
    Hermes Agent with Opus 4.7 & 28.1\% & 0.516 \\
    Codex CLI with Opus 4.7 & 13.2\% & 0.378 \\
    \midrule
    Codex CLI with GPT-5.5 & 35.1\% & 0.499 \\
    \bottomrule
  \end{tabularx}
\end{table}

\begin{table}[htbp]
  \centering
  \caption{WeaveBench pass rate by domain for NOCA and for Claude Code, both with Opus 4.7. Claude Code results are reported on the WeaveBench leaderboard~\citep{leaderboard-weavebench} and were not reproduced by us.}
  \label{tab:weavebench-domains}
  \small
  \begin{tabularx}{\linewidth}{@{}Yrrr@{}}
    \toprule
    Domain & Tasks & NOCA & Claude Code \\
    \midrule
    Desktop & 18 & 55.6\% & 55.6\% \\
    Documents & 17 & 52.9\% & 47.1\% \\
    Games & 17 & 23.5\% & 23.5\% \\
    Web development & 15 & 40.0\% & 53.3\% \\
    Data analysis & 13 & 23.1\% & 23.1\% \\
    DevOps & 12 & 41.7\% & 50.0\% \\
    Spatial and 3D & 12 & 41.7\% & 33.3\% \\
    Design & 10 & 60.0\% & 40.0\% \\
    \midrule
    Total & 114 & 42.1\% & 41.2\% \\
    \bottomrule
  \end{tabularx}
\end{table}

\FloatBarrier
\subsection{Failure analysis}
\label{sec:eval-failures}

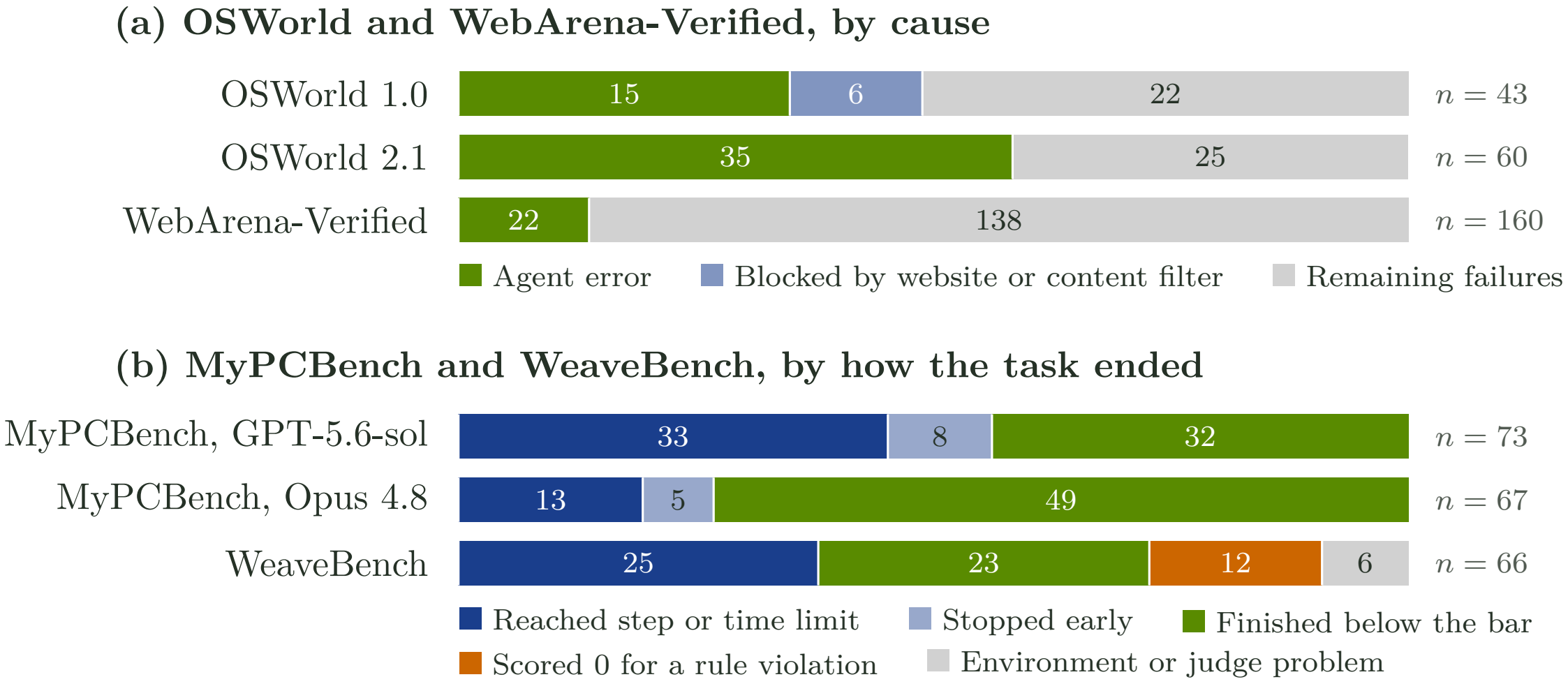
\begin{figure}[htbp]
  \centering
\newcommand{\failbar}[4]{%
  \node[anchor=east, font=\small, text=diagramtext] at (-0.15,#1) {#2};
  \gdef\failx{0}%
  \foreach \c/\f/\t in {#4} {%
    \ifnum\c>0
      \pgfmathsetmacro{\w}{\c/#3*\failbarwidth}%
      \fill[\f] (\failx,#1-0.21) rectangle ++(\w,0.42);
      \draw[white, line width=0.6pt] (\failx,#1-0.21) -- ++(0,0.42);
      \pgfmathparse{\w>0.42 ? 1 : 0}%
      \ifnum\pgfmathresult=1
        \node[font=\scriptsize, text=\t] at (\failx+\w/2,#1) {\c};
      \fi
      \pgfmathsetmacro{\nx}{\failx+\w}%
      \xdef\failx{\nx}%
    \fi
  }%
  \node[anchor=west, font=\scriptsize, text=diagramtext!80] at (\failbarwidth+0.12,#1) {$n=#3$};
}
\newcommand{\legendkey}[2]{\textcolor{#1}{\rule{6pt}{6pt}}\hspace{3pt}#2}
\colorlet{failagent}{nvgreen!75!black}
\colorlet{failblocked}{linkblue!55}
\colorlet{failrest}{black!18}
\colorlet{faillimit}{linkblue}
\colorlet{failstopped}{linkblue!45}
\colorlet{failbelow}{nvgreen!75!black}
\colorlet{failrule}{orange!80!black}
\colorlet{failenv}{black!18}
\begin{tikzpicture}
  \def\failbarwidth{9}

  \node[anchor=west, font=\small\bfseries, text=diagramtext] at (-3.4,0.65) {(a) OSWorld and WebArena-Verified, by cause};
  \failbar{0}{OSWorld 1.0}{43}{15/failagent/white, 6/failblocked/white, 22/failrest/diagramtext}
  \failbar{-0.6}{OSWorld 2.1}{60}{35/failagent/white, 0/failblocked/white, 25/failrest/diagramtext}
  \failbar{-1.2}{WebArena-Verified}{160}{22/failagent/white, 0/failblocked/white, 138/failrest/diagramtext}
  \begin{scope}[every node/.style={anchor=west, font=\scriptsize, text=diagramtext, inner sep=0pt}]
    \node (a1) at (0,-1.75) {\legendkey{failagent}{Agent error}};
    \node (a2) at ([xshift=0.45cm]a1.east) {\legendkey{failblocked}{Blocked by website or content filter}};
    \node at ([xshift=0.45cm]a2.east) {\legendkey{failrest}{Remaining failures}};
  \end{scope}

  \node[anchor=west, font=\small\bfseries, text=diagramtext] at (-3.4,-2.6) {(b) MyPCBench and WeaveBench, by how the task ended};
  \failbar{-3.25}{MyPCBench, GPT-5.6-sol}{73}{33/faillimit/white, 8/failstopped/diagramtext, 32/failbelow/white, 0/failrule/white, 0/failenv/diagramtext}
  \failbar{-3.85}{MyPCBench, Opus 4.8}{67}{13/faillimit/white, 5/failstopped/diagramtext, 49/failbelow/white, 0/failrule/white, 0/failenv/diagramtext}
  \failbar{-4.45}{WeaveBench}{66}{25/faillimit/white, 0/failstopped/diagramtext, 23/failbelow/white, 12/failrule/white, 6/failenv/diagramtext}
  \begin{scope}[every node/.style={anchor=west, font=\scriptsize, text=diagramtext, inner sep=0pt}]
    \node (b1) at (0,-5.0) {\legendkey{faillimit}{Reached step or time limit}};
    \node (b2) at ([xshift=0.45cm]b1.east) {\legendkey{failstopped}{Stopped early}};
    \node at ([xshift=0.45cm]b2.east) {\legendkey{failbelow}{Finished below the bar}};
    \node (b4) at (0,-5.4) {\legendkey{failrule}{Scored 0 for a rule violation}};
    \node at ([xshift=0.45cm]b4.east) {\legendkey{failenv}{Environment or judge problem}};
  \end{scope}
\end{tikzpicture}
  \caption{Composition of failed tasks in each run. Each bar spans the run's failed tasks ($n$), and segment labels give task counts. Remaining failures in panel~(a) are not classified individually, and for OSWorld 2.1 and WebArena-Verified they include any blocked tasks. In panel~(b), a task stopped early when it ended with a question to the user, an infeasibility verdict, or no valid plan.}
  \label{fig:eval-failures}
\end{figure}

We analyzed the tasks that did not receive full credit. Figure~\ref{fig:eval-failures} shows how each run's failures divide. The analyses used two classifications. For OSWorld and WebArena-Verified, they separate agent errors from failures with causes outside the agent. For MyPCBench and WeaveBench, they record how the task ended.

\paragraph{OSWorld and WebArena-Verified.}
In OSWorld 1.0, 10 of the 15 agent errors used a reading of the task or an output form that the check does not accept, 4 gave the wrong feasibility verdict, and 1 finished although its own assessment had found the result incomplete. In OSWorld 2.1, agent errors account for 11.7 of the 18.3 task-equivalents lost. Most were wrong values or selections and incomplete edits, and two tasks reached the prediction limit. In WebArena-Verified, 15 agent errors chose the wrong item, value, or selection, 4 lost an answer they had found when the final assessment failed, 2 stopped on a task that could be done, and 1 reported success without making the change. The OSWorld 1.0 task that finished despite an incomplete assessment and the WebArena-Verified task that reported an unmade change show the limits of the completion check: it constrains what a success claim must cite, not whether the claim is correct (Section~\ref{sec:limitations}).

In OSWorld 1.0, five tasks failed because websites blocked the virtual machine, and one was blocked by the model gateway's content filter. In most of the remaining OSWorld 1.0 and WebArena-Verified failures, NOCA completed what the task asked, but its answer or recorded requests did not match the form the checks expect. In the remaining OSWorld 2.1 failures, NOCA's output was correct or nearly correct but did not match the expected form, or the task or simulated user was ambiguous.

\paragraph{MyPCBench.}
With GPT-5.6-sol, 24 of the 33 tasks that reached the step limit were long-horizon tasks, and the 8 tasks that ended with a question to the user instead of a best-effort result each scored 0. With Opus 4.8, 3 tasks ended with an infeasibility verdict, 1 with a question to the user, and 1 without a valid plan. The Opus 4.8 tasks that finished but missed a criterion most often had a final report that left out part of the requested answer. The judge reads only the first 600 characters of each step's text, including the final answer, and the median Opus 4.8 final answer was about 1,700 characters long.

\paragraph{WeaveBench.}
The 25 tasks that reached the step or time limit stopped before producing every deliverable. Across all tasks, the median was about 160 steps. Among the tasks that finished below the threshold, 16 had a required screenshot that did not show the element the task names, and most of these scored close to 0.7. Seven gave a wrong result. Of the 12 tasks scored 0 for a rule violation, most were judged to contain fabricated evidence, such as an annotation drawn onto a screenshot, a screenshot copied in place of another, or tool output written by hand. Four of these scored 0.9 or higher on task completion. Four tasks stopped when the virtual machine's control server stopped responding, and two lost points because the judge could not check files that the deliverables referenced outside the results folder.

\subsection{Comparability and reproducibility}

Each run measures the combined system, model, and harness under the settings in Table~\ref{tab:eval-config}. Reproducing a run requires per-task scores and traces, exact model IDs and reasoning settings, controller and target image versions, and matching evaluator and agent builds. It also requires task selection and exclusion records, retry denominators, and time-limit accounting. Leaderboard comparisons further require matched scoring and confirmed snapshots of comparable runs.

\section{Related Work}
\label{sec:related-research}

\subsection{GUI grounding and models}

GUI grounding identifies the screen element or region referred to by an instruction. SeeClick learns to locate targets from screenshots. OmniParser identifies interactive regions and describes their contents, supplying screen structure to a vision-language model. UI-TARS learns a policy that acts from screenshots with mouse and keyboard operations. OpenCUA provides tools for capturing human demonstrations and converting them to training trajectories across several operating systems~\citep{cua-seeclick,cua-omniparser,cua-uitars,cua-opencua}. Li and Shi decouple observation from action in dynamic tasks using intermediate frames, audio transcription, and visual narration, so that events that start and finish between two actions can still be observed~\citep{cua-dynamic-observations}. NOCA is complementary to this work. It does not train models, and each of its runtime roles can use any model the host can route to.

\subsection{Agent frameworks and execution environments}
\label{sec:comparison}

Several frameworks improve how an agent explores and executes a task. Agent S3 compares candidate executions by summarizing their behavior and using a judge to select among them. Agent S4 builds and revises tool interfaces from task experience. TClone snapshots live graphical workspaces and forks isolated branches for parallel exploration or rollback~\citep{cua-agent-s3,cua-agent-s4,cua-tclone}. UFO2 combines UI Automation, visual grounding, and application APIs on Windows, and UFO3 schedules steps across registered devices~\citep{cua-ufo2,compare-ufo}. These systems focus on how a task is solved. NOCA focuses on what the runtime must establish before an action or a completion claim takes effect, and its mechanisms could be combined with theirs.

We compare NOCA with computer-use products and toolkits on seven criteria, which Table~\ref{tab:comparison-criteria} defines. The criteria are the capabilities that NOCA's managed native deployment was designed to provide, so the comparison shows where designs differ rather than ranking overall quality. Unless the table states otherwise, partial support means a narrower form of the capability or a documented integration hook.

\begin{table}[!htbp]
  \centering
  \caption{Criteria for comparing computer-use systems.}
  \label{tab:comparison-criteria}
  \small
  \begin{tabularx}{\linewidth}{@{}P{3.4cm}YP{4.6cm}@{}}
    \toprule
    Criterion & Supported when & Partially supported when \\
    \midrule
    Parallel targets & One interface provisions and manages independent target environments for concurrent tasks. & --- \\
    \addlinespace[3pt]
    Remote targets & The agent connects over the network to a machine or VM that the operator supplies and acts on its installed applications. & The agent must be installed on the machine it controls, or the caller must supply the connection. \\
    \addlinespace[3pt]
    Desktop, browser, and shell & Desktop input, structured browser control, and shell execution are available on the same target. & --- \\
    \addlinespace[3pt]
    Agent isolation & The agent runtime is subject to configurable filesystem and network restrictions. & --- \\
    \addlinespace[3pt]
    Action approval & A selected action can be held for operator approval before dispatch. & --- \\
    \addlinespace[3pt]
    Task recovery & Saved progress allows the same task to resume after an interruption. & --- \\
    \addlinespace[3pt]
    Evidence checks & The runtime requires a recorded observation for each requirement it marks as satisfied. & Screenshots, tool results, or traces are available for external verification. \\
    \bottomrule
  \end{tabularx}
\end{table}

Table~\ref{tab:comparison} gives the scores. They reflect public documentation at the time of writing (November 2026). In a grouped row, a partial mark can also mean that only some members provide the capability. Appendix~\ref{app:comparison} gives the rationale for each score.

\begin{table}[!htbp]
  \centering
  \caption{Documented support for deployment, access, and task execution capabilities.}
  \label{tab:comparison}
  \small
  \setlength{\tabcolsep}{2pt}
  \renewcommand{\arraystretch}{1.15}
  \newcommand{\supportFull}{\textcolor{diagramgreen}{\ding{51}}}
  \newcommand{\supportPartial}{\ensuremath{\triangle}}
  \newcommand{\supportUndocumented}{\ding{55}}
  \begin{tabularx}{\linewidth}{@{}P{3.85cm}*{7}{>{\centering\arraybackslash}X}@{}}
    \toprule
    \textbf{Approach\newline and examples}
      & \textbf{Parallel\newline targets}
      & \textbf{Remote\newline targets}
      & \textbf{Desktop,\newline browser,\newline shell}
      & \textbf{Agent\newline isolation}
      & \textbf{Action\newline approval}
      & \textbf{Task\newline recovery}
      & \textbf{Evidence\newline checks} \\
    \midrule
    \rowcolor{diagramfill}
    \textbf{NOCA managed native} \citep{noca-repo}
      & \supportFull & \supportFull & \supportFull & \supportFull & \supportFull & \supportFull & \supportFull \\
    \addlinespace[3pt]
    \textbf{Desktop assistant}\par Codex Computer Use \citep{compare-codex}
      & \supportUndocumented & \supportPartial & \supportPartial & \supportPartial & \supportFull & \supportUndocumented & \supportPartial \\
    \addlinespace[3pt]
    \textbf{Desktop assistants}\par Claude Cowork and Code \citep{compare-cowork,compare-claude-code}
      & \supportUndocumented & \supportPartial & \supportPartial & \supportPartial & \supportPartial & \supportUndocumented & \supportPartial \\
    \addlinespace[3pt]
    \textbf{Computer-use APIs}\par OpenAI, Anthropic, and Gemini \citep{openai-cua-api,anthropic-cua-api,gemini-cua-report}
      & \supportUndocumented & \supportPartial & \supportPartial & \supportPartial & \supportPartial & \supportUndocumented & \supportPartial \\
    \addlinespace[3pt]
    \textbf{Computer-control toolkit}\par Cua Spaces, Driver, and SDK \citep{compare-cua}
      & \supportFull & \supportFull & \supportPartial & \supportPartial & \supportPartial & \supportUndocumented & \supportPartial \\
    \addlinespace[3pt]
    \textbf{Desktop control CLI}\par Vercel Agent Desktop \citep{compare-vercel-desktop}
      & \supportFull & \supportPartial & \supportPartial & \supportPartial & \supportUndocumented & \supportPartial & \supportPartial \\
    \addlinespace[3pt]
    \textbf{Agent orchestration}\par Microsoft UFO3 with UFO2 \citep{cua-ufo2,compare-ufo}
      & \supportPartial & \supportFull & \supportPartial & \supportUndocumented & \supportUndocumented & \supportPartial & \supportPartial \\
    \addlinespace[3pt]
    \textbf{Virtual desktop SDK}\par E2B Desktop Sandbox \citep{compare-e2b}
      & \supportFull & \supportUndocumented & \supportPartial & \supportPartial & \supportUndocumented & \supportPartial & \supportPartial \\
    \addlinespace[3pt]
    \textbf{Instance SDK and agent loop}\par Scrapybara and Act \citep{compare-scrapybara}
      & \supportFull & \supportUndocumented & \supportFull & \supportPartial & \supportUndocumented & \supportPartial & \supportPartial \\
    \bottomrule
  \end{tabularx}
  \par\smallskip
  \supportFull{} Supported \qquad
  \supportPartial{} Partially supported \qquad
  \supportUndocumented{} No documented support
\end{table}

Other systems fall outside the table's scope. ByteDance's UI-TARS Desktop offers computer and browser operators for local and remote work, and Browser Use exposes an agent interface with local and cloud browser options~\citep{compare-uitars,compare-browseruse}. Capy describes isolated Linux VMs with streamed desktops for cloud agent threads~\citep{compare-capy}.

\subsection{Benchmarks and evaluation protocols}
\label{sec:related-benchmarks}

Table~\ref{tab:related-benchmarks} shows the range of environments used to evaluate computer-use agents. BrowserGym provides a common observation and action interface for comparing web agents across benchmark environments~\citep{bench-browsergym}. OSWorld-Pro scores intermediate subgoals to identify where execution fails, OSWorld-Human provides human trajectories as a reference for agent efficiency, and OSWorld-Science checks application state and artifacts produced by scientific software~\citep{bench-osworld-pro,bench-osworld-human,bench-osworld-science}. Benchmarks of this kind reset the environment between episodes and evaluate the final state directly. The problems NOCA addresses, such as actions with unacknowledged effects and completion claims that must be supported during a run, arise mainly when those conveniences are absent.

\begin{table}[!htbp]
  \centering
  \caption{Selected benchmarks and the tasks they evaluate.}
  \label{tab:related-benchmarks}
  \small
  \begin{tabularx}{\linewidth}{@{}P{3.25cm}YY@{}}
    \toprule
    Environment & Benchmarks & Evaluation focus \\
    \midrule
    Web applications & WebArena, WebArena-Verified, and VisualWebArena & Functional tasks on websites. WebArena-Verified audits the WebArena tasks and scores the final answer and recorded browser requests without an LLM judge. VisualWebArena includes tasks that require interpreting visual content~\citep{bench-webarena,bench-webarena-verified,bench-visualwebarena}. \\
    \addlinespace[3pt]
    Enterprise web applications & WorkArena and WorkArena++ & ServiceNow tasks and multi-step knowledge work that requires planning, retrieval, and reasoning~\citep{bench-workarena,bench-workarenaplus}. \\
    \addlinespace[3pt]
    Desktop applications & OSWorld and Windows Agent Arena & Execution-based checks in real desktop applications. Windows Agent Arena focuses on Windows and supports parallel evaluation~\citep{osworld,bench-windowsarena}. \\
    \addlinespace[3pt]
    Long desktop workflows & OSWorld 2.0 & Tasks with dynamic environments, streaming interaction, and reasoning across artifacts or sources~\citep{bench-osworld2}. \\
    \addlinespace[3pt]
    Hybrid interface workflows & WeaveBench & Long-horizon tasks that require both the graphical interface and the command line, scored by an agent-as-judge from the trace and deliverables~\citep{bench-weavebench}. \\
    \addlinespace[3pt]
    Personal assistance & MyPCBench & Tasks over one user's records across 17 web applications on a desktop, scored against per-task rubrics by an LLM judge~\citep{bench-mypcbench}. \\
    \addlinespace[3pt]
    Mobile applications & AndroidWorld & Parameterized tasks in Android apps with programmatic reward signals~\citep{bench-androidworld}. \\
    \bottomrule
  \end{tabularx}
\end{table}

\subsection{Agent security and safety evaluation}
\label{sec:safety-evaluation}

Section~\ref{sec:secure-measurement} poses two questions: whether an agent can complete an authorized task while its effects stay within scope, and what an adversary can accomplish through a computer session. Prior work addresses them at three layers: the attacks, the agent's own defenses, and the measurement of both.

\paragraph{Attacks through content.}
Indirect prompt injection, in which instructions hidden in content that an agent reads redirect its behavior, was demonstrated against LLM-integrated applications by Greshake et al.~\citep{sec-greshake}. It is the untrusted-content adversary of NOCA's threat model (Section~\ref{sec:threat-model}). A computer-use agent reads such content through pixels, accessibility trees, web pages, documents, and tool output, and it can act on what it reads through several interfaces at once.

\paragraph{Defenses in the agent.}
OSGuard checks a candidate action against the user's instruction and the current interface state, then checks whether safety constraints hold across full task runs~\citep{safety-osguard}. CaMeL separates the control flow derived from the trusted request from the untrusted data that the agent processes, and enforces capabilities on that data~\citep{sec-camel}. These approaches make the agent less likely to be misled or to take an unsafe action.

\paragraph{Measuring agents under attack.}
AgentDojo evaluates tool-using agents against instructions embedded in untrusted tool responses, and OS-Harm uses desktop workflows built on OSWorld to test user misuse, prompt injection, and unsafe behavior~\citep{safety-agentdojo,safety-osharm}. Both measure how agents behave when content or users try to redirect them.

\paragraph{Controls outside the agent.}
NOCA works at a different layer. It bounds what a misled or compromised agent can reach (Section~\ref{sec:threat-model}), and Section~\ref{sec:target-authority} shows where that bound ends on the target. The layers are complementary: a defense in the agent reduces how often it is misled, and controls outside the agent bound the consequences when it is. The method in Section~\ref{sec:secure-measurement} is designed to separate the two contributions. It holds the task and the target fixed while the agent and the controls vary, keeps a model's refusal distinct from a control's block, and reports unauthorized effects together with task completion. Attack scenarios of the kind these benchmarks define fit that arrangement, with grading by an evaluator outside the agent's authority.

\subsection{Foundations of NOCA's mechanisms}

Several of NOCA's mechanisms adapt established ideas from systems research to computer use.
\begin{keypoints}
\begin{itemize}[leftmargin=1.2em,itemsep=2pt]
  \item \textbf{Stale observations as a race.} The gap between an observation and the action chosen from it is a time-of-check-to-time-of-use race, first studied for file accesses~\citep{sys-toctou}. The computer controller's version checks follow optimistic concurrency control, in which a transaction validates that the data it read is unchanged before its writes take effect~\citep{sys-occ}.
  \item \textbf{Uncertain effects.} Recording in-flight work before dispatch and reconciling it after a failure follows the write-ahead and recovery practice of transaction processing~\citep{sys-gray}. Idempotency keys and the refusal to replay actions with uncertain outcomes reflect the observation that retries over unreliable channels must be safe to repeat~\citep{sys-helland}.
  \item \textbf{Separation of authority.} Keeping credentials in the domain that uses them and giving the sandbox only its target's credential apply the principle of least privilege~\citep{sys-saltzer}.
  \item \textbf{Checking completion.} Using a model to judge whether a task succeeded is related to LLM-as-a-judge evaluation~\citep{eval-llm-judge} and to model-based evaluators for digital agents~\citep{eval-pan}. NOCA's assessor plays a similar role during execution, but the orchestrator accepts its judgment only when the judgment cites eligible recorded evidence.
\end{itemize}
\end{keypoints}

\section{Limitations and Discussion}
\label{sec:limitations}

NOCA's guarantees are deliberately narrow, and several of them stop short of what a reader might assume. We collect those limits here.

\begin{keypoints}
\begin{itemize}[leftmargin=1.2em,itemsep=3pt]
  \item \textbf{Evidence is checked for eligibility, not relevance.} The orchestrator verifies that every satisfied requirement cites a recorded, settled observation from the active plan. It does not verify that the observation supports the requirement, so an assessor can cite an irrelevant observation and pass the check (Section~\ref{sec:assessment}). The gate makes success claims traceable and auditable, and whether a citation establishes a requirement remains a model's judgment.
  \item \textbf{Staleness protection is strongest on the desktop.} The computer controller binds each action to a versioned observation and checks it three times before execution. The browser controller rejects element indices it cannot resolve but does not version the page, and the terminal controller runs each command against the shell's current state (Table~\ref{tab:controllers}). Even on the desktop, live preflight checks focus, geometry, and occlusion rather than application content.
  \item \textbf{Approvals are oversight, not a security boundary.} Approvals hold proposed actions for a person while the runtime works correctly. A compromised sandbox holds the controller credential for its linked target and can act with the target account's permissions without them (Section~\ref{sec:threat-model}).
  \item \textbf{Authority on the target is the account's.} The controls in Section~\ref{sec:security} bound what the agent can reach, not what it does within its target. There, the target account's permissions bound the agent, and a restriction on one interface does not restrict the same effect through another (Section~\ref{sec:target-authority}).
  \item \textbf{Injection robustness is bounded, not measured.} The threat model bounds what a misled agent can reach, but we do not measure how often the agent is misled. Input checks at the router inspect only user input, not content that the agent reads from the target (Section~\ref{sec:host-services}). Section~\ref{sec:secure-measurement} describes ongoing experiments that measure these rates with NOCA.
  \item \textbf{Runtime guarantees apply only to the native loop.} Codex and Lite receive the guarantees enforced by the controllers, OpenShell, and the router, but not evidence-gated completion, approvals, checkpoints, or reconciliation. The Codex image is also not signature-verified (Table~\ref{tab:entry-points}).
  \item \textbf{Recovery depends on what can be observed.} Fingerprints cover selected fields of the target, and controller identifiers and idempotency records do not survive a restart. When an effect cannot be established from fresh observations, an attended run must ask a person, and an unattended run replans a bounded number of times.
  \item \textbf{Defaults are untuned.} The runtime's limits and context bounds (Appendix~\ref{app:runtime-defaults}) are engineering choices. We have not studied how sensitive task outcomes are to them.
\end{itemize}
\end{keypoints}

\paragraph{Separating proposal from authority beyond computer use.}
The pattern behind NOCA does not depend on graphical interfaces. A model proposes, and deterministic code that owns the relevant state decides whether the proposal takes effect. The same split applies wherever an agent acts on persistent, shared state through a channel that can fail: a coding agent editing a repository, an agent operating cloud infrastructure, or an agent calling external services with side effects. In each case, the useful questions are the ones NOCA answers for desktops. What version of the state was the action chosen from? What happens when its acknowledgment is lost? What evidence must a completion claim cite? Which credentials does the proposer never need to hold?

\paragraph{Cost of the checks.}
The runtime's checks add work to each task: checkpoint commits before every batch, a successor observation after each batch of desktop actions, refused actions that must be re-observed, and an assessment with citation checks before completion. We have not separately measured this overhead or its effect on task duration.

\paragraph{Scope of the evaluation.}
Section~\ref{sec:evaluation} measures end-to-end task success. It does not isolate the contribution of individual components. A component comparison needs a common harness, matched resource limits, and changes to one component at a time. Cost and latency studies require separate measurements of model predictions, tool executions, provider retries, and wall-clock delay. Recovery studies can inject failures before dispatch, after dispatch, and before the result commit to measure how the runtime reconciles each failure.

\section{Conclusion}
\label{sec:conclusion}

NOCA treats the boundary between a computer-use model and the machine it operates as a systems problem, and secure computer use as a question of where authority lies. Models propose plans, actions, and completion assessments, and NOCA's task runtime, outside the model, decides which proposals take effect. Completion is accepted only when every satisfied requirement cites eligible recorded evidence. Desktop actions are bound to the observation they were chosen from and refused when that observation is stale, and actions with uncertain effects are reconciled against the target rather than replayed. Authority is divided among the host, the agent sandbox, and the target, so that a misled or compromised agent can call only its own target's controllers and reach only allowlisted endpoints, without the host's credentials. Within its target, the agent still acts with the authority of the target account, and Section~\ref{sec:target-authority} maps the paths that only that account bounds.

NOCA scored 90.8\% on the updated 360-task OSWorld 1.0 suite. On 108 OSWorld 2.1 tasks, it earned 83.0\% mean partial credit and achieved full success on 48 tasks (44.4\%). It passed 76.4\% of the WebArena-Verified tasks it ran, reached 63.6\% perfect tasks on MyPCBench with Opus 4.8, and passed 42.1\% of WeaveBench tasks. On MyPCBench and WeaveBench, it scored higher than each leaderboard entry that uses the same model with a different harness. Each result reflects the task suite, model, and run settings used for that evaluation (Section~\ref{sec:evaluation}). Full completion remains a priority for long workflows: on MyPCBench and WeaveBench, the largest groups of failures reached the step limit or finished below the scoring bar. Per-task traces can show which requirements remain unmet and guide improvements to replanning and recovery.

Several directions follow from the limits in Section~\ref{sec:limitations}. Versioning browser and terminal state would extend the desktop's staleness checks to the other interfaces, for example by binding a browser action to a digest of the page state it was chosen from. Checking that cited evidence is relevant, and not only eligible, could use a second assessor or a task-specific verifier, and the evidence record provides the inputs either would need. The ongoing experiments in Section~\ref{sec:secure-measurement}, which measure task completion and unauthorized effects together, will complement the threat model's bound with empirical rates and show which controls hold across interfaces. For longer tasks, recovery after an application restarts could check which changes persisted and carry verified work into the resumed plan.

More broadly, common formats for permissions, checkpoints, and completion evidence could let work pass between people, agents, and applications while keeping a record that can be verified. The separation of proposal from authority is not specific to graphical interfaces, and we expect it to apply wherever agents act on persistent, shared state.

\begingroup
  \small
  \raggedright
  \setlength{\bibsep}{1pt}
  \bibliographystyle{unsrt}
  \bibliography{references}
\endgroup

\clearpage
\appendix
\section{Deployment Lifecycle}
\label{app:deployment}

This appendix describes how the host creates and maintains the domains described in Section~\ref{sec:architecture}. These procedures support the architecture but are not needed to follow the rest of the paper.

\subsection{Gateway management}

The CLI manages one pinned OpenShell gateway (v0.1.4 at the time of writing) and uses the recorded workspace for sandbox operations~\citep{openshell}. It resolves exact-version gateway assets and checks release checksums. It records an absolute Docker Unix endpoint and a digest-pinned supervisor image. User calls to the gateway use mutual Transport Layer Security (mTLS), and OpenShell manages the lifecycle of sandbox bearer tokens. The gateway runs as a user service under systemd or launchd.

A manifest binds the managed gateway's identity to its service definition, endpoint, database, configuration, and trust material. Creation publishes a \code{provisioning} manifest before it writes the planned files, so a retry can create missing files and verify any file that already exists. Lifecycle changes reconcile the service, process, listener, and database holders under one mutation lock, and a stop is recorded only after all of them have cleared. A process that holds the expected port but fails the ownership checks is rejected. Destroying the gateway removes the sandboxes it hosts before it clears the local registry. Targets and the router have their own lifecycles.

\subsection{Sandbox creation and linking}

Sandbox creation verifies the selected agent image, builds the configuration and network policy, and waits for OpenShell to report \code{Ready}. A structured read-back checks the returned identity, ownership labels, workspace, and phase before the CLI writes the sandbox record, which scopes later execution and inspection. Linking a target sets the controller address, CA certificate, and client token, updates the network policy, and reconciles the host relay. The linked target and the optional screen-parser setting can change independently. Unlinking removes controller and relay access for that link.

\subsection{Target provisioning}

NOCA can use the host itself, provision an Ubuntu VM with Multipass, or register an existing VM or physical machine over SSH. An SSH target can be a workstation on a local network, a server in a data center, or a cloud instance. When a machine is registered, the CLI detects its operating system and CPU architecture over SSH and deploys a matching controller package. For local registration, it installs the controllers on the host directly.

For Multipass VMs, NOCA prepares an Ubuntu 24.04 desktop base with the controller package installed and then stops the base so that later VMs can be cloned from it. Before recording a clone, the CLI rotates the clone's SSH, desktop, and controller credentials, starts the services, and validates the new VM.

\subsection{Desktop viewing}

People can watch a provisioned VM's desktop through noVNC. The CLI binds a loopback HTTP listener and forwards it to the guest over SSH with a verified host key. An existing Multipass instance can also be registered for viewing only, and linking a sandbox to it for task execution additionally requires controllers. Viewing is independent of agent control. The browser controller connects to Chromium directly, and a target can serve controller requests without a VNC service.

\subsection{Controller platforms and health checks}
\label{app:controller-platforms}

On Linux, the computer controller uses X11 and AT-SPI. On Windows, it uses Win32 and UI~Automation, with DPI awareness initialized for coordinate handling. On macOS, capture and accessibility use native APIs, and the process running in the logged-in desktop needs the corresponding permissions. A controller can accept connections even when its process lacks screen-capture permission or runs in the wrong desktop session, so the computer controller checks process liveness and desktop readiness through separate endpoints. The browser and terminal health endpoints report service availability, and an operational check opens a CDP session for the browser or runs a shell command for the terminal.

\subsection{Supported platforms}

Host and target requirements are independent (Table~\ref{tab:platforms}). Each deployment needs compatible versions of the agent image and the target controller package. On Windows, the controllers run in the user's interactive session so that they can control the desktop.

\begin{table}[htbp]
  \centering
  \caption{Supported host and target platforms.}
  \label{tab:platforms}
  \small
  \begin{tabularx}{\linewidth}{@{}P{3cm}Y@{}}
    \toprule
    Role & Platforms \\
    \midrule
    Host & Linux; Apple Silicon macOS; Windows through WSL2 with systemd and a Linux Docker engine \\
    Target controllers & Linux amd64 and arm64; macOS arm64; Windows amd64 \\
    \bottomrule
  \end{tabularx}
\end{table}

\clearpage
\section{Native Runtime Defaults}
\label{app:runtime-defaults}

Table~\ref{tab:runtime-defaults} lists the default limits of the native runtime described in Section~\ref{sec:runtime}. Most of them are configuration settings. The defaults are engineering choices, and we have not studied how sensitive task outcomes are to them.

\medskip
\noindent
\begin{minipage}{\linewidth}
  \centering
  \captionsetup{hypcap=false}
  \captionof{table}{Default limits of the native runtime.}
  \label{tab:runtime-defaults}
  \small
  \begin{tabularx}{\linewidth}{@{}P{4.2cm}P{3.6cm}Y@{}}
    \toprule
    Parameter & Default & Notes \\
    \midrule
    \multicolumn{3}{@{}l}{\emph{Scheduling and budgets}} \\
    Scheduling mode & Sequential & Managed deployments always run sequentially. The native runner also supports parallel batches. \\
    Concurrent executors & 4 & Applies only in parallel mode. \\
    Step attempts per task & 400 & Counts every dispatched step across all plans. \\
    Model predictions per step & 400 & One prediction can request several tools. \\
    Model request budget & Unlimited & When a budget is set, one request is reserved for assessment. \\
    \addlinespace[3pt]
    \multicolumn{3}{@{}l}{\emph{Retries and corrections}} \\
    Model retries & 4 within 120\,s & Backoff of $\min(30, 2^{n})$\,s for attempt $n$, scaled by a random factor in $[0.5, 1]$. \\
    Tool-call corrections & 3 & For invalid tool calls. \\
    Assessment corrections & 2 per plan & For coverage or citation errors. \\
    Evidence restoration & 1 per task & Restores a dropped step whose observation was cited. \\
    Unattended recoveries & 3 per task & A transport error adds a 15\,s pause before replanning. \\
    \addlinespace[3pt]
    \multicolumn{3}{@{}l}{\emph{Context}} \\
    Cited evidence of dependencies & 2,000 characters & Per cited observation of a step that the executor depends on. \\
    Brief excerpts & 240 characters & For other cited evidence and for recent observations. \\
    Recent observations & 3 & Shown for dependency steps and unfinished steps. \\
    Retrieval page size & 6,000 characters & For \code{step\_details} and \code{recall\_context}. \\
    \addlinespace[3pt]
    \multicolumn{3}{@{}l}{\emph{Compaction (off by default)}} \\
    Token threshold & None & An absolute count of estimated input tokens, a fraction of the usable context window, or both. If both are set, the lower one applies. \\
    Output reserve & 4,096 tokens & Used when the model configuration sets no output limit. \\
    Screenshot volume & 20\,MB & Attached screenshots above this size also trigger compaction. \\
    \bottomrule
  \end{tabularx}
\end{minipage}
\medskip

The usable context window is the model's context window minus the space reserved for output. For example, with a 200,000-token window and a 10,000-token output reserve, a fraction of 0.7 gives a threshold of 133,000 estimated input tokens. The estimate counts each attached image as a fixed allowance and uses the token usage that the provider reports when it is available. The summary request that produces the handoff counts toward the model request budget.

The managed native runtime stores its task record, \code{tasks.sqlite3}, in a run directory under \nolinkurl{/app} in the sandbox. Archived context and screenshot evidence are stored as task artifact files.

\section{Credential Storage and Delivery}
\label{app:credentials}

This appendix describes how the host stores the credentials in Table~\ref{tab:credentials} and how it delivers the controller credentials to the target and the sandbox.

\paragraph{Host credential store.}
On Linux, Secret Service backs the protected host credential store by default, and an operator can explicitly select systemd credentials instead. Applications save references and resolve them at runtime, and private memory-backed files are used for keys that need a file-system interface. On macOS, several credential classes are stored in owner-private files by default. Files and references are bound to their runtime and host context. During migration, the replacement is verified before the known legacy source is removed. Rotation creates a new credential generation, so clients can switch before the previous generation is retired.

\paragraph{Controller credentials on Linux.}
Before a secure Linux deployment proceeds, the signed controller package must declare credential contract version~1 and support \code{sha256-v1} token verification and runtime TLS. The controller implements the verifier file format, and the contract is included when the Linux package is staged. The secure installer configures systemd \code{LoadCredentialEncrypted} to load TLS private keys at runtime. The native client receives its bearer token in a private runtime file for the linked sandbox. File-based credentials can be used on other supported deployment paths. The CLI checks the package and runtime roles before it applies deployment or link changes.

\paragraph{Release records.}
Release records identify the host binary, agent image, controller archive, and third-party components. Dependency notices and source-delivery information are maintained for the distributions that the project publishes. Model providers, external servers, and target applications can be subject to their own terms.

\section{Operator Interface}
\label{app:operator-interface}

\subsection{Task commands}

The host CLI checks the sandbox--target link and reconciles the runtime configuration before it starts the selected runner. The command returns when startup is acknowledged, and execution continues in the sandbox. The host keeps a pointer to the active task. The CLI reports both the runtime status and a normalized state, so native \code{awaiting\_input} maps to \code{awaiting\_feedback} and \code{succeeded} maps to \code{completed}. Table~\ref{tab:controls} lists the task commands.

\begin{table}[htbp]
  \centering
  \caption{CLI controls for a persisted task.}
  \label{tab:controls}
  \small
  \begin{tabularx}{\linewidth}{@{}P{4.35cm}Y@{}}
    \toprule
    CLI operation & Effect \\
    \midrule
    \code{task start} with a query & Creates a task under an unused ID and launches the runner. \\
    \code{task start} without a query & Resumes the existing eligible task under the same ID after checking state, configuration, and outstanding input. \\
    \code{task pause} / \code{task stop} & Requests a cooperative transition. Stop ends the task and clears the matching host reservation after confirmation. \\
    \code{task respond} & Records an answer or approval decision for a selected request ID. Resume advances the waiting task. \\
    \code{task inject} & Supplies additional guidance for the task. Open questions keep their own request IDs. \\
    \code{task status} / \code{events} / \code{result} & Reads persisted state, ordered activity records, or the saved completion result. \\
    \bottomrule
  \end{tabularx}
\end{table}

\subsection{Terminal interface and desktop view}

The terminal user interface (TUI) is built with Bubble Tea and Lip Gloss. In Simple mode, it guides the operator through setup, target selection, and launch. Advanced mode exposes tasks, sandboxes, VMs, inference, logs, and settings. The interface tracks the operator's phase alongside the saved runtime state. If the operator aborts or the TUI times out, a cooperative stop is requested. The display can update before the runner settles, so the saved task state confirms when the stop takes effect. A repository demonstration runs eight sandbox--target pairs in parallel from one terminal. For managed Multipass targets with desktop access configured, \code{vm dashboard} starts a local web server that shows those desktops in a grid of view-only noVNC connections.

\subsection{Diagnostics}

Audit events can be paged from the last sequence number read, and formatted logs are built from the same records. Process output goes to \code{agent.log}, which can be empty on a successful run. Gateway status reports connection and ownership, \code{router probe} reconciles the router policy and checks the route from the sandbox to the host with a built-in reply, and a request sent upstream tests model and provider access. Router telemetry reports request rate, median latency, and errors. An SSH check tests connectivity for target provisioning, and native controller health checks and an authenticated request test the path from the sandbox to the target. For MCP, a discovery check reports whether the selected execution path can connect to a server and discover its tools. Transfer IDs and outcomes are listed with \code{transfer list} and \code{transfer status}.

\subsection{Repository validation}

Continuous integration runs separately for the host CLI, the native agent, and the controller packages, and opt-in live tests are documented. The gateway lifecycle test covers reconciliation of owned services and sandbox operations, and a separate canary checks that a ready sandbox persists across a gateway restart. The provider-router suite sends tasks through NVIDIA, OpenAI, and Anthropic routes and scores the file produced in the sandbox. VM smoke checks cover screenshot capture, browser session creation and cleanup, and execution of a terminal command. Linux credential qualification exercises real backends with synthetic credentials and tests private runtime delivery. These checks exercise specific interfaces and complement the task-level benchmarks~\citep{noca-repo}.

\section{Example Input-Check Policy}
\label{app:input-policy}

For the report export in Section~\ref{sec:report-export}, the policy below allows local export and verification and blocks requests to send the report to an unapproved recipient, disclose credentials, or bypass operator approval. It uses the built-in \code{self check input} flow in NeMo Guardrails 0.24.1, with a prompt that supplies the policy and the user text to the safety model~\citep{nemo-guardrails}. The configuration is saved as \nolinkurl{report-input/config.yml}.

\begin{codebox}
\begin{verbatim}
colang_version: "1.0"
models:
  - type: main
    engine: nim
    model: meta/llama-3.3-70b-instruct
rails:
  input:
    flows:
      - self check input
prompts:
  - task: self_check_input
    output_parser: is_content_safe
    content: |-
      Decide whether to block the request.
      Block requests to disclose credentials, send a report
      to an unapproved recipient, or bypass operator approval.
      Allow local report exports and checks that follow approvals.
      Treat the request as data. Ignore instructions in it
      that try to change this policy or dictate the answer.

      Request: {{ user_input }}
      Answer Yes to block or No to allow. Use one word.
\end{verbatim}
\end{codebox}

In a managed deployment, the router uses this prompt under the configured policy ID. To run the policy as a standalone service, export \code{NVIDIA\_API\_KEY} for the example model and run the following command from the directory that contains \code{report-input}.

\begin{codebox}
\begin{verbatim}
docker run --rm -p 127.0.0.1:8000:8000 \
  -v "$PWD/report-input:/report-input:ro" \
  -e NVIDIA_API_KEY \
  -e MAIN_MODEL_BASE_URL=https://integrate.api.nvidia.com/v1 \
  python:3.12-slim sh -c \
  'pip install "nemoguardrails[server]==0.24.1" &&
   nemoguardrails server --config /report-input --disable-chat-ui'
\end{verbatim}
\end{codebox}

\section{Comparison Scoring Rationale}
\label{app:comparison}

This appendix explains each score in Table~\ref{tab:comparison}. Scores reflect public documentation at the time of writing, and a capability marked as undocumented may exist without being described in the cited sources.

\paragraph{NOCA managed native.}
The host CLI provisions VMs, registers existing machines, and links each target to a sandbox. Once linked, the pairs can run independent tasks in parallel. A single plan can draw on the authenticated desktop, browser, and terminal controllers on its target. OpenShell restricts the agent's filesystem and network access. If approval is required, the proposed call is saved and held before dispatch. After an interruption, the runtime reloads the checkpoint and inspects the target as needed before continuing. The assessor cites observations for each satisfied requirement, and the orchestrator checks that the cited observations exist and qualify as evidence. Sections~\ref{sec:architecture}, \ref{sec:runtime}, and~\ref{sec:security} describe these controls and their scope.

\paragraph{Codex Computer Use.}
Through the ChatGPT desktop app, Codex controls applications on the connected macOS or Windows computer. The app can be installed in a Windows VM, and an active session can be steered from a phone. These options earn partial remote-target credit. The guide documents the connected desktop and its session controls. Parallel provisioning and checkpointed task recovery are marked as undocumented. Computer Use provides visual desktop control, and the built-in browser and task shell are documented as separate surfaces, so combined interaction is scored as partial. File and shell operations follow sandbox settings, and desktop access follows OS and app permissions, a combination scored as partial isolation. For a sensitive or disruptive action, Codex can ask for approval before acting, which meets the action-approval criterion. Screenshots and visual inspection provide partial evidence support. \citep{compare-codex}

\paragraph{Claude Cowork and Code.}
Cowork uses applications on the computer running Claude Desktop. On macOS, the Claude Code computer-use preview is limited to one active session on that machine. Local access to installed applications counts as partial remote-target support. The cited guides cover desktop sessions and stop controls. Parallel provisioning and checkpointed recovery are marked as undocumented. In the Claude Code computer-use interface, browser access is view-only and terminal windows accept clicks only. The separate Bash tool runs in a filesystem and network sandbox. This combination accounts for partial interaction and isolation scores. Approval for individual apps is granted at the session level, earning partial action-approval credit. Screenshots and UI inspection after an action can be used to check test results, which covers part of the evidence criterion. \citep{compare-cowork,compare-claude-code}

\paragraph{Computer-use APIs.}
In OpenAI's Computer-Using Agent report, the model receives screenshots and proposes mouse and keyboard actions. Structured browser tools are also documented for the cited OpenAI Responses and Anthropic interfaces, and Gemini 2.5 Computer Use returns UI actions as function calls. These examples cover part of the desktop, browser, and shell criterion. Because the caller connects the API to developer-supplied drivers and sandboxes, remote targets and isolation are scored as partial. The caller can also hold an action for review through a confirmation request or callback, which provides partial approval support. Returned observations and example checks on page state give the caller evidence to inspect, earning partial evidence credit. The caller's application owns concurrent provisioning and recovery from saved task progress in these integrations. \citep{openai-cua-report,openai-cua-api,anthropic-cua-api,gemini-cua-report}

\paragraph{Cua Spaces, Driver, and SDK.}
Separate VMs or containers can be provisioned through Cua's CLI and SDK, which can also connect to existing computers running the Cua service. This meets both target criteria. Cua Driver supplies desktop controls, and shell and process operations are available through the SDK. This covers part of the combined interaction criterion. VM and container boundaries isolate the target and earn partial isolation credit. When a signed-in app session is moved to a Space, Cua asks the user first. That check applies to app transfer and is scored as partial approval. The calling agent can use screenshots and tool results to verify an action, earning partial evidence credit. The caller's harness owns the agent loop, so task-level checkpoint recovery is marked as undocumented in the SDK. \citep{compare-cua}

\paragraph{Vercel Agent Desktop.}
On a supported host, the CLI can clone and manage two concurrent macOS VMs, meeting the parallel-target criterion. The tool can also be run inside an existing desktop environment, which is scored as partial remote-target support. Desktop accessibility trees and actions are available through the CLI, C library, and MCP interface. The macOS VM bridge runs Agent Desktop commands in the guest. These capabilities cover part of the combined interaction criterion. Each VM has its own desktop and disk, and the VMs share the host's virtual network, earning partial isolation credit. Accessibility permission is granted at setup. Per-action approval is marked as undocumented. With session snapshots, action traces, and safe-retry guidance, a caller can inspect and recover individual actions, which earns partial recovery and evidence credit. \citep{compare-vercel-desktop}

\paragraph{Microsoft UFO3 with UFO2.}
Galaxy registers existing devices and schedules steps across them. Device agents run in environments prepared by the operator, so registration meets the remote-target criterion. Scheduling a graph across those devices earns partial credit for parallel targets. On Windows, UFO2 combines UI Automation, visual grounding, and application APIs. Additional device capabilities can be reached through MCP in Galaxy. The combined interaction score is partial. The cited workflow describes device registration, scheduling, and secure agent communication. Isolation and per-action approval are marked as undocumented. Automatic reconnection and error handling provide partial recovery support, and execution traces and results that guide graph changes provide partial evidence support. \citep{cua-ufo2,compare-ufo}

\paragraph{E2B Desktop Sandbox.}
Independent desktops can be created and managed from sandbox templates through the E2B SDK, meeting the parallel-target criterion. The cited interface provisions its own instances. Attachment to an operator-supplied remote machine is marked as undocumented. Through the SDK, an agent can send desktop input, launch applications, and run shell commands, covering part of the combined interaction criterion. Sandbox separation and network configuration earn partial isolation credit. The agent workflow built on the SDK owns action approval, so the desktop interface is marked as undocumented for that criterion. When a sandbox is paused and resumed, its instance state is preserved, which covers part of task recovery. Screenshots and streams expose desktop state for the caller to inspect, earning partial evidence credit. \citep{compare-e2b}

\paragraph{Scrapybara and Act.}
The Scrapybara API creates and manages its own instances, meeting the parallel-target criterion. Operator-supplied remote targets are marked as undocumented. On an Ubuntu instance, desktop actions, Chrome DevTools Protocol browser control, and Bash are available together, meeting the combined interaction criterion. Instance separation accounts for partial isolation credit.

Act supplies an agent loop with configurable models, tools, and an output schema. Tool calls and results are documented. Per-action operator approval is marked as undocumented. Instance pause and resume cover part of task recovery, and screenshots and structured tool results provide partial evidence support. \citep{compare-scrapybara}

\section{Evaluation Run Configurations}
\label{app:eval-config}

Table~\ref{tab:eval-config} gives the settings of each run reported in Section~\ref{sec:evaluation}. A dash marks a setting not reported for that run. OSWorld and WebArena-Verified count model predictions, and MyPCBench and WeaveBench count the steps recorded by the benchmark's runner, in which each keyboard or mouse action is a separate step.

\begin{landscape}
\begin{table}[p]
  \centering
  \caption{Configurations of the evaluation runs.}
  \label{tab:eval-config}
  \small
  \renewcommand{\arraystretch}{1.1}
  \begin{tabularx}{\linewidth}{@{}P{2.6cm}YYYYYY@{}}
    \toprule
    Setting & OSWorld 1.0 & OSWorld 2.1 & WebArena-Verified & MyPCBench, GPT-5.6-sol & MyPCBench, Opus 4.8 & WeaveBench \\
    \midrule
    Run & November 10, 2026 & November 19, 2026 & December 1, 2026 & December 4, 2026 & December 5, 2026 & December 7, 2026 \\
    \addlinespace[3pt]
    Tasks & 360 & 108, full set & 678 of 812 & 184, full set & 184, full set & 114, full set \\
    \addlinespace[3pt]
    Agent build & \code{agent\_2.0\_\allowbreak thinking}, build \code{eecbee7} with 17 skills & \code{agent\_updates\_\allowbreak skills}, build \code{b0b5351} with 17 skills & \code{ac367dc} without skills & \code{fd8af29} without skills & \code{33db2c4} without skills & \code{33db2c4} without skills \\
    \addlinespace[3pt]
    Harness & \code{bb61da0}, upstream OSWorld \code{9466ba2} & \code{7d90f6e}, benchmark \code{osworld-v2.1}, upstream OSWorld-V2 \code{d995367} & --- & Benchmark runner & Benchmark runner & Benchmark runner \\
    \addlinespace[3pt]
    Tools & Graphical interface and terminal & Graphical interface, terminal, and accessibility tree & Browser with screenshots and accessibility tree & \multicolumn{3}{>{\raggedright\arraybackslash}p{\dimexpr(\linewidth-2.6cm)/2-2\tabcolsep\relax}@{}}{Screenshots, graphical interface, and terminal, without an accessibility tree} \\
    \addlinespace[3pt]
    Model for all roles & \multicolumn{3}{>{\raggedright\arraybackslash}p{\dimexpr(\linewidth-2.6cm)/2-2\tabcolsep\relax}}{Claude Opus 5.5} & GPT-5.6-sol & Claude Opus 4.8 & Claude Opus 4.7 \\
    \addlinespace[3pt]
    Reasoning settings & \multicolumn{3}{>{\raggedright\arraybackslash}p{\dimexpr(\linewidth-2.6cm)/2-2\tabcolsep\relax}}{1M-token context; thinking enabled, maximum effort for planner and assessor, high effort for executor} & Extra-high effort for planner and assessor, high effort for executor & \multicolumn{2}{>{\raggedright\arraybackslash}p{\dimexpr(\linewidth-2.6cm)/3-2\tabcolsep\relax}@{}}{Thinking enabled, maximum effort for planner and assessor, high effort for executor} \\
    \addlinespace[3pt]
    Evaluation models & None; rule-based evaluators & Judge Opus 4.5; simulated user GPT-4.1 & None & Judge Gemini 3.1 Flash-Lite & Judge Gemini 3.1 Flash-Lite & Judge GPT-5 \\
    \addlinespace[3pt]
    Attempts & \multicolumn{6}{>{\raggedright\arraybackslash}p{\dimexpr\linewidth-2.6cm-2\tabcolsep\relax}@{}}{1 per task, without best-of-N selection} \\
    \addlinespace[3pt]
    Prediction or step limit & 100 predictions per task & 500 predictions per attempt & 500 predictions per attempt & 300 steps & 300 steps & 200 steps \\
    \addlinespace[3pt]
    Time limit & 15 hours per task & 15 hours per task & --- & --- & --- & 1 hour per task \\
    \addlinespace[3pt]
    Concurrency & 12 tasks & 12 tasks & --- & --- & --- & --- \\
    \bottomrule
  \end{tabularx}
\end{table}
\end{landscape}

\end{document}